\RequirePackage{fix-cm}
\PassOptionsToPackage{table}{xcolor}
\documentclass{fairmeta}
\definecolor{metabg}{HTML}{DEF3E7} 

\DeclareFontShape{T1}{optimistic}{b}{it}{<-> s * [0.88] optimistic}{}

\usepackage{amsmath,amsfonts,bm}

\def\eqref#1{equation~\ref{#1}}

\def\1{\bm{1}}

\DeclareMathAlphabet{\mathsfit}{\encodingdefault}{\sfdefault}{m}{sl}
\SetMathAlphabet{\mathsfit}{bold}{\encodingdefault}{\sfdefault}{bx}{n}

\usepackage{amssymb}
\usepackage{float,wrapfig,needspace}
\usepackage{tabularx,longtable,ragged2e}
\usepackage{algorithm,algpseudocode}
\protected\def\ATcorr{\ensuremath{\dagger}}

\title{Ordered Action Transport for\\Generative Robot Policies}
\author[1,*]{Guanting Ye}
\author[2,*]{Wenhao Yu}
\author[2]{Fangchuan Wang}
\author[2]{Jiahao Li}
\author[2]{Haohan Geng}
\author[2]{Sai Li}
\author[3]{Qiyan Zhao}
\author[4]{Xiaofeng Zhang}
\author[5]{Mingkai Li}
\author[1]{Sin-Chi Kuok}
\author[2]{Jianmin Ji}
\author[1,\ATcorr]{Ka-Veng Yuen}

\affiliation[1]{University of Macau}
\affiliation[2]{University of Science and Technology of China}
\affiliation[3]{Institute of Automation, Chinese Academy of Sciences}
\affiliation[4]{Soochow University}
\affiliation[5]{Hong Kong Polytechnic University}

\contribution[*]{Equal contribution.}
\contribution[\ATcorr]{Corresponding author.}

\abstract{
Generative robot policies, including vision-language-action models (VLAs) and world-action models (WAMs), generate an action chunk by jointly refining a sequence of action tokens, one per future action. These tokens inherit rotary position encoding (RoPE), which relates two tokens by how many steps apart they are. However, existing positional encodings represent action-token relations primarily by their positions in the sequence, overlooking the motion induced by the  actions are taken and in what order. We propose \textbf{Action-Transport RoPE (AT-RoPE)}, which advances the encoding at each step by a rotation determined by the action rather than by a fixed one. Each current noisy action parameterizes an orthogonal operator, and these operators are composed in execution order, so that the prefix transformations of two tokens differ by the composition of the actions between them. AT-RoPE reduces to RoPE-style rotation when the step is action-independent and to an order-insensitive summed prefix when the operators commute. For backbones with rotary attention, a complementary pathway further conditions query-key matching on the actions being compared. Across four VLA and WAM backbones, AT-RoPE improves success on LIBERO and RoboTwin~2.0 for every backbone, with consistent gains on long-horizon tasks, and improves zero-shot robustness on LIBERO-Pro and LIBERO-Plus. Ablations confirm that ordered composition outperforms prefix-free and summed-prefix alternatives, and rollouts with AT-RoPE are smoother.
}

\correspondence{Ka-Veng Yuen (\email{kvyuen@um.edu.mo})}
\metadata[Keywords]{Generative robot policies, rotary position encoding, action transport}
\hypersetup{pdftitle={Ordered Action Transport for Generative Robot Policies},
            pdfauthor={Guanting Ye, Wenhao Yu, Fangchuan Wang, Jiahao Li, Haohan Geng, Sai Li, Qiyan Zhao, Xiaofeng Zhang, Mingkai Li, Sin-Chi Kuok, Jianmin Ji, Ka-Veng Yuen}}

\begin{document}
\begingroup
\tcbset{
  right=3.8cm,
  overlay={
    \node[
      anchor=north east,
      inner sep=0pt,
      blend mode=multiply
    ]
    at ([xshift=-3mm,yshift=-1.5mm]frame.north east)
    {\includegraphics[
      width=2.65cm,
      height=1.65cm,
      keepaspectratio
    ]{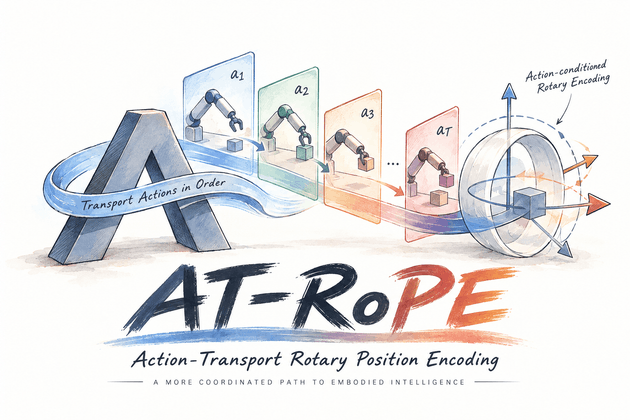}};
  }
}
\maketitle
\endgroup

\section{Introduction}
\label{sec:introduction}
Recent generative Vision-Language-Action models (VLAs) and World-Action Models (WAMs) jointly refine continuous action chunks through diffusion or flow matching~\citep{black2024pi0,pmlr-v305-black25a,Bi_2026_CVPR,yuan2026fastwam}.
At each refinement step, these models jointly update the actions within a chunk, whose positions correspond to successive execution time steps.
The quality of a generated chunk thus depends on both the individual actions and their relationships across time.
For robotic manipulation, these relationships matter for both task completion and motion smoothness during execution.
This motivates studying how action content and intended execution order can jointly structure the representations used during generation.

Existing decoders can learn cross-action dependencies through content-dependent attention and iterative denoising.
Standard rotary position encoding (RoPE) supplies index-dependent rotations, while action-dependent relationships are learned through token representations and their interactions~\citep{su2021roformer}.
CoPE and CARoPE further show how positional structure can be conditioned on context or token content~\citep{golovneva2024cope,veisi2025carope}.
LieRE generalizes rotary encoding through learnable skew-symmetric generators~\citep{ostmeier2025lierelierotationalpositional}, while PaTH accumulates data-dependent transformations to model relative positions within attention~\citep{yang2026pathattentionpositionencoding}.
Related work on path development represents sequential data through ordered products of matrix exponentials~\citep{lou2024pathdevelopmentnetworkfinitedimensional}.
In generative robot policies, however, candidate actions evolve throughout iterative refinement while their intended execution order remains fixed.
This leads us to ask: \textbf{\textit{Can composing action-conditioned feature transformations in temporal order help models better exploit dependencies within an action chunk?}}

\begin{figure}[!t]
    \centering
    \includegraphics[width=\linewidth]
    {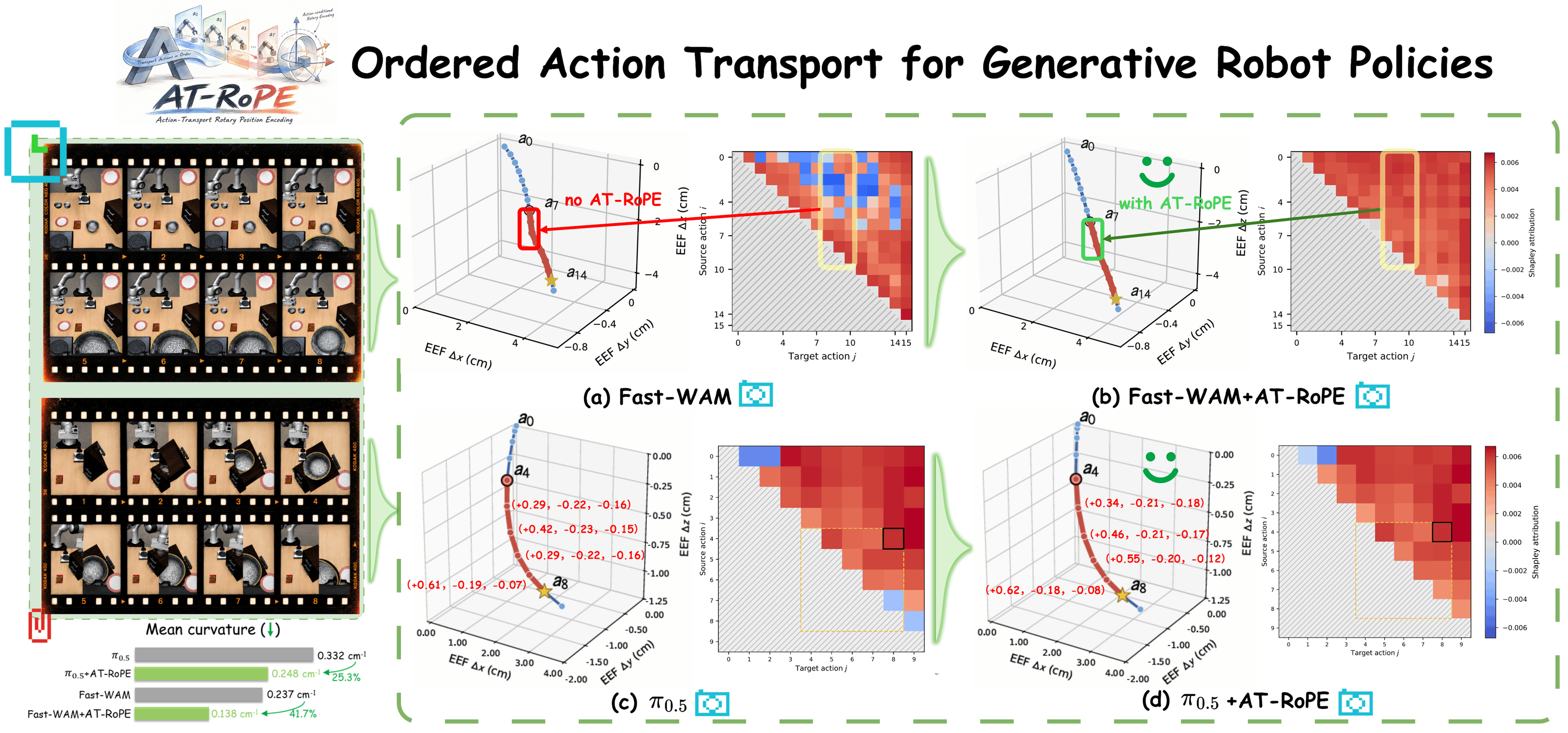}
    \caption{\textbf{Selected trajectories and attention-edge attributions.}
    Fast-WAM and $\pi_{0.5}$ are compared with and without AT-RoPE.
    Shapley maps report marginal contributions of selected attention connections
    to reducing target-position prediction loss; positive contributions cover
    more connections in the displayed comparisons with AT-RoPE.}
    \label{fig:teaser}
\end{figure}

\begin{figure}[!t]
    \centering
    \includegraphics[width=0.86\linewidth]{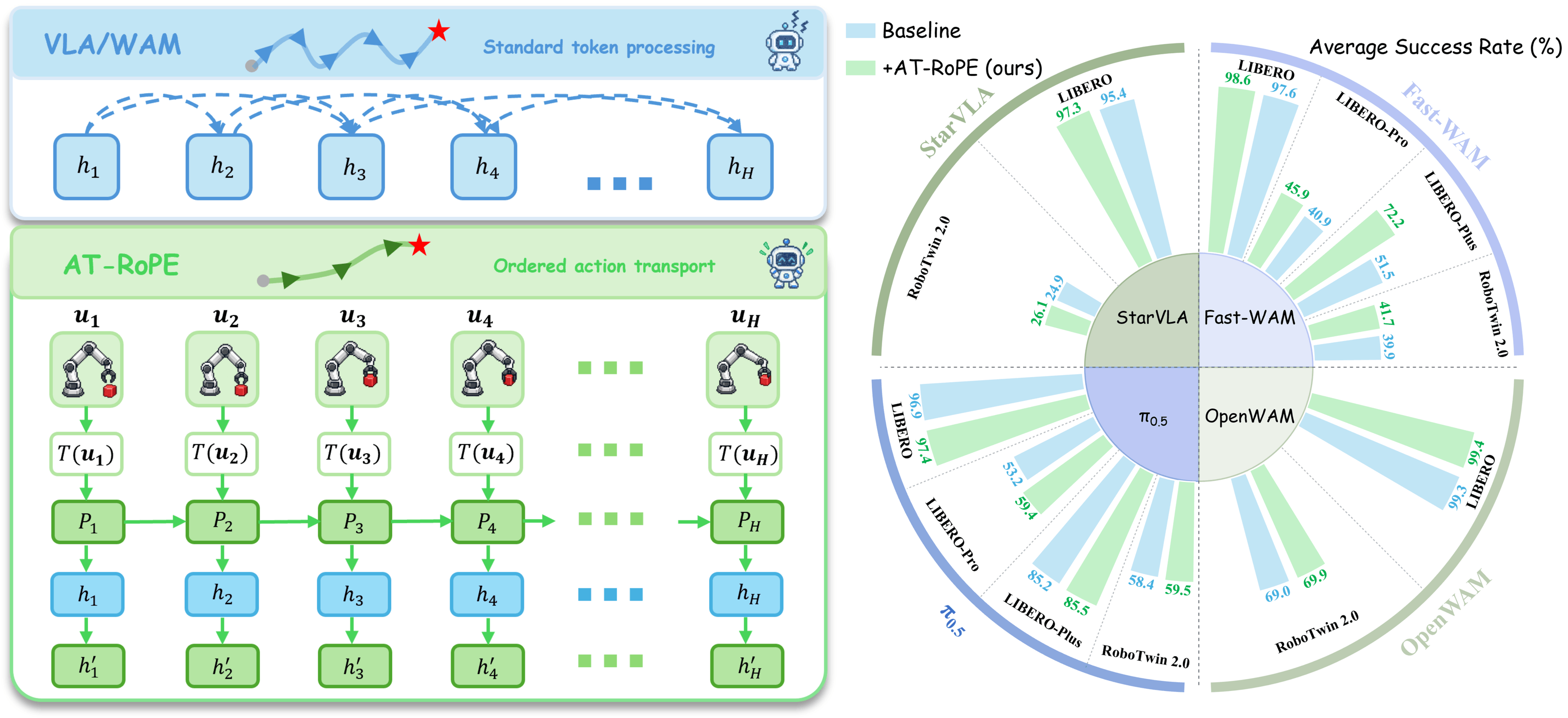}
    \caption{\textbf{Ordered action transport and performance overview.}
    \textbf{Left, top:} content-dependent interactions among native action tokens.
    \textbf{Left, bottom:} current noisy actions parameterize feature operators
    composed in temporal order within the chunk; the resulting prefixes condition
    updates to the original token representations before decoding.
    \textbf{Right:} success-rate comparisons for the illustrated backbones
    and evaluation settings.}
    \label{fig:ordered_transport}
\end{figure}

We propose \textbf{Action-Transport Rotary Position Encoding (AT-RoPE)}, a rotary-inspired module for \emph{ordered action-conditioned feature transport} (Figure~\ref{fig:ordered_transport}).
At each refinement step, the current noisy actions parameterize learned orthogonal operators.
Through \emph{ordered prefix composition}, these operators are accumulated in temporal order to construct a prefix-dependent transformation for each action position.
A \emph{gated token update} incorporates the resulting transformation into the original token through a residual connection, explicitly conditioning its representation on preceding actions.
The operator family permits noncommuting transformations, allowing ordered products to distinguish different orderings of the same prefix actions.
The prefixes are recomputed at every refinement step, while the decoder continues to refine the entire chunk jointly.

We integrate this ordered token-transport module into both VLA and WAM backbones.
In our WAM implementations, we additionally propose \emph{local action-conditioned Q/K modulation} after native RoPE.
This supplementary module directly conditions attention comparisons on the individual actions involved, complementing the prefix information supplied through token transport.
Learned gates regulate both the token updates and the Q/K modulation, and the integrations retain the backbone's positional encoding, attention mask, and training objective.

We evaluate AT-RoPE on four backbones spanning VLA and WAM policies using LIBERO and RoboTwin~2.0, with additional robustness evaluation on LIBERO-Pro.
AT-RoPE improves benchmark-average success over each corresponding baseline on both main benchmarks, with gains on LIBERO-Long across all evaluated backbones.
Beyond task success, the analyzed rollouts show lower mean end-effector trajectory curvature with AT-RoPE (Figure~\ref{fig:teaser}).
A further Fast-WAM case study shows a lower proportion of high-frequency energy in the velocity spectrum (Figure~\ref{fig:coordination_analysis}).
Structural ablations test the contributions of ordered composition and the two interfaces, while prediction-loss-based attention attribution characterizes selected predictive dependencies.
Our contributions are:
\begin{itemize}
    \item \textbf{Ordered action transport.}
     We propose AT-RoPE, the first method, to compose action-conditioned feature operators in temporal order for joint action-chunk refinement,
 enabling token updates to depend explicitly on preceding actions and their order.
    \item \textbf{Complementary decoding interfaces.} We integrate ordered token transport into both VLA and WAM backbones, with supplementary local post-RoPE Q/K modulation in our WAM implementations to directly condition attention matching on action content.
    \item \textbf{Manipulation performance and execution behavior.} We demonstrate improved benchmark-average success on robotic manipulation tasks. Selected rollout analyses further show lower mean end-effector trajectory curvature and a reduced proportion of high-frequency velocity energy. Real-world executions with AT-RoPE further illustrate sequential object packing, cylinder insertion, and dynamic object manipulation.
\end{itemize}

\section{Analysis and Motivation}
\label{sec:atrope_analysis}

\paragraph{Predictive utility of candidate-action context.}
We examine whether current noisy candidate actions provide useful context for joint action prediction and whether AT-RoPE improves the model's use of this context. We consider generative VLA and WAM policies that jointly refine an action chunk $\mathbf{u}_{1:H}$ at refinement time $\tau$, where $H$ is the chunk length and $i$ indexes intended execution order. These action variables are perturbed demonstration actions during training and the current noisy iterate during inference.

\begin{figure}[!t]
    \centering
    \includegraphics[width=\linewidth]{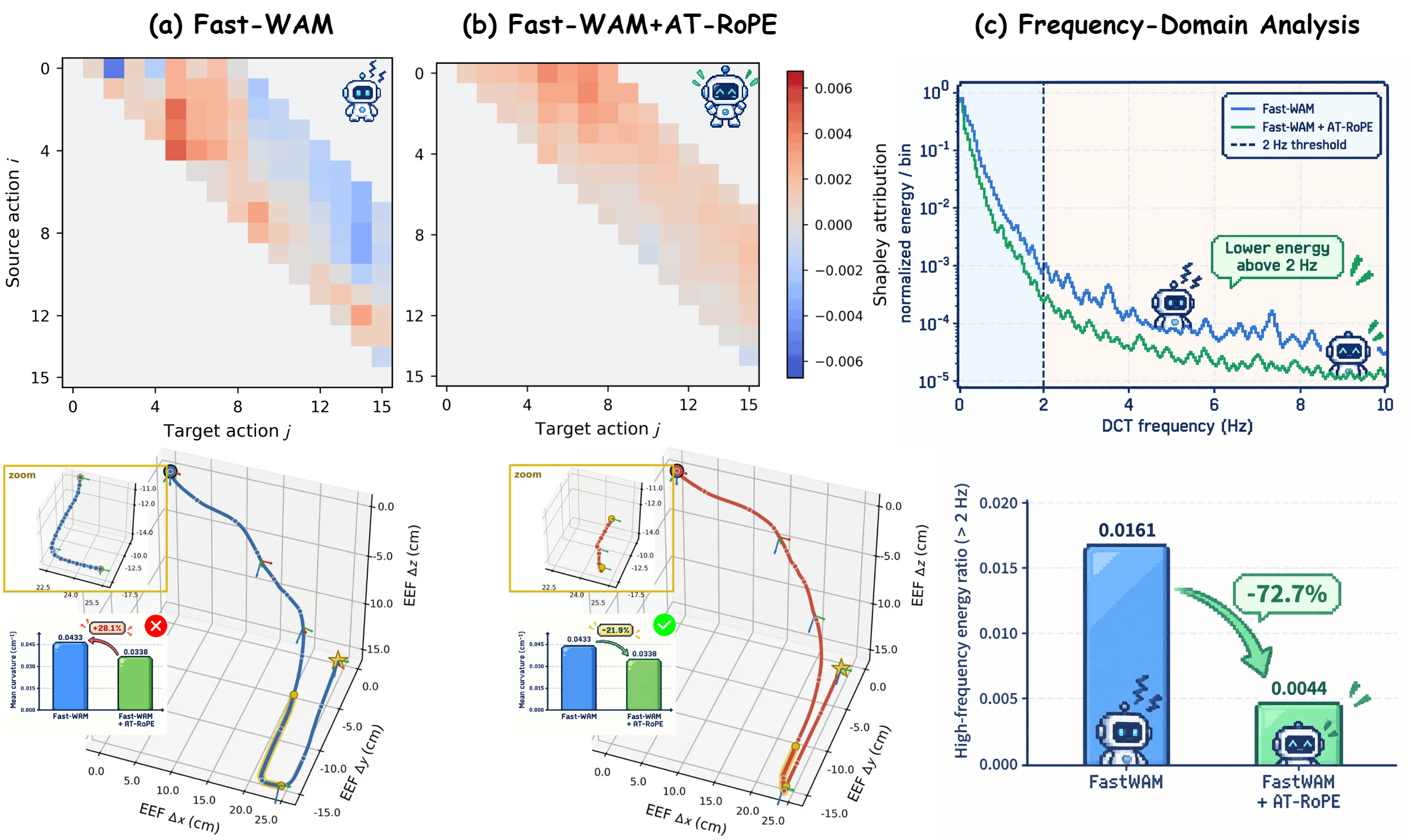}
    \caption{\textbf{Candidate-action dependencies and execution dynamics.}
    A Fast-WAM case study supplements the comparisons in Figure~\ref{fig:teaser}.
    Attention-edge Shapley maps quantify the predictive contributions of selected
    preceding-action connections. End-effector trajectories and local enlargements
    characterize path geometry, while signed-velocity DCT spectra describe
    temporal variation.}
    \label{fig:coordination_analysis}
\end{figure}

\noindent\textbf{Players and coalitions.}
For each target action token at position $j$ in the current
noisy action chunk, we consider a set of preceding action
tokens indexed by $\mathcal{N}_j \subseteq \{1,\ldots,j-1\}$. Each selected source token is treated as a \emph{player}, whose contribution to predicting the target action is evaluated through its designated K/V attention connections to token $j$. A \emph{coalition} $S\subseteq\mathcal{N}_j$ specifies which of these source tokens can contribute through the tested connections. Concretely, target token $j$ can attend to the keys and values of source tokens in $S$ through these connections, whereas the corresponding connections from tokens in $\mathcal{N}_j\setminus S$ are masked.

\noindent\textbf{Value function and attribution.}
Let $\mathcal{L}_j(S)$ denote the native target-position prediction
loss under coalition $S$.
We define the coalition value as
$v_j(S)=-\mathcal{L}_j(S)$, so that lower prediction loss
corresponds to higher value.
The Shapley contribution of player $i$ is

\begin{equation}
    \phi_{i\rightarrow j}
    =
    \mathbb{E}_{\pi}\!\left[
        v_j\!\left(\mathcal{S}_i^\pi\cup\{i\}\right)
        -
        v_j\!\left(\mathcal{S}_i^\pi\right)
    \right],
    \label{eq:action_shapley}
\end{equation}
where $\pi$ is a uniformly random permutation of $\mathcal{N}_j$, and $\mathcal{S}_i^\pi$ contains the players preceding $i$ in that permutation. The permutation is used only to compute marginal contributions; candidate execution positions remain unchanged. Thus, $\phi_{i\rightarrow j}>0$ indicates that retaining the selected information route $i\rightarrow j$ reduces the target-position prediction loss on average, corresponding to a positive marginal predictive contribution.

Figure~\ref{fig:teaser} shows selected comparisons, with a further Fast-WAM case study in Figure~\ref{fig:coordination_analysis}. The attribution measures the tested attention routes under the specified masking intervention. In AT-RoPE, action information can also enter target representations through ordered token transport, which remains active during this intervention. The maps therefore characterize selected attention-edge contributions, rather than all cross-action information flow. Trajectory geometry provides a separate descriptive view of execution; lower curvature alone does not establish better task performance.

\section{Methodology}
\label{sec:atrope_method}

\subsection{Ordered action transport}
\label{sec:atrope_prefix}
\label{sec:atrope_operators}
 We first construct composable per-action operators, then accumulate them in chunk order to condition later token updates on preceding actions.

\paragraph{Action-conditioned operators.}
A coefficient network produces $\mathbf{c}_i=f(\mathbf{u}_i)\in\mathbb{R}^{K}$ using layer normalization and an affine projection with a fixed output scale, where $K$ is the number of generators. Selected feature channels are partitioned into blocks of width $p$. For block $b$, the skew-symmetric generator is
\begin{equation}
    \mathbf{A}_i^{(b)}
    =\sum_{m=1}^{K}c_{im}
    \frac{\mathbf{B}_m^{(b)}-(\mathbf{B}_m^{(b)})^{\top}}{\sqrt{p}},
    \label{eq:atrope_generator}
\end{equation}
where $\mathbf{B}_m^{(b)}\in\mathbb{R}^{p\times p}$ is learned, $c_{im}$ is the $m$-th coefficient, and $m$ indexes the generators. Assembling these blocks with zeros on untouched channels gives $\mathbf{A}_i\in\mathbb{R}^{D\times D}$. Its per-action operator is $\mathbf{U}_i=\exp(\mathbf{A}_i)$, where $\exp$ denotes the matrix exponential, evaluated blockwise without materializing the full matrix. The generator parameters are shared across sequence positions.

The construction builds on matrix-exponential sequence representations and learned rotational encodings, using the current action variables to parameterize decoder-feature transformations.

Since $\mathbf{A}_i^{\top}=-\mathbf{A}_i$, its exponential satisfies
\begin{equation*}
    \mathbf{U}_i^{\top}\mathbf{U}_i
    =
    \exp(-\mathbf{A}_i)\exp(\mathbf{A}_i)
    =
    \mathbf{I}_D.
\end{equation*}
Consequently,
$\|\mathbf{U}_i\mathbf{x}\|_2=\|\mathbf{x}\|_2$
for any $\mathbf{x}\in\mathbb{R}^{D}$.
Products of these operators therefore preserve feature norms before residual mixing, allowing action-conditioned transformations to accumulate without amplifying or attenuating the feature norm.
With multiple generators and block width $p>2$, the operator family can represent noncommuting rotations. For a learned pair with a nonzero commutator, reversing their order changes the composition:
\begin{equation*}
    \mathbf{U}_i\mathbf{U}_j-\mathbf{U}_j\mathbf{U}_i
    =
    [\mathbf{U}_i,\mathbf{U}_j]
    \neq
    \mathbf{0},
\end{equation*}
where $[\mathbf{U}_i,\mathbf{U}_j]$ denotes the commutator. By contrast, summed-generator aggregation satisfies $\exp(\mathbf{A}_i+\mathbf{A}_j)=\exp(\mathbf{A}_j+\mathbf{A}_i)$
and cannot distinguish this reordering. Ordered composition can thus retain distinctions in candidate execution order that are lost by summation. This is an expressive capacity of learned feature transformations, not a prescribed model of physical pose transitions.

\paragraph{Ordered prefix composition.}
Starting from the identity $\mathbf{P}_0=\mathbf{I}_D$, we evolve
\begin{equation}
    \mathbf{P}_i=\mathbf{P}_{i-1}\mathbf{U}_i,
    \label{eq:atrope_prefix}
\end{equation}
where $\mathbf{I}_D$ is the $D\times D$ identity matrix and $\mathbf{P}_i$ contains the first $i$ action-conditioned operators. The recurrence creates a direct route from preceding actions to later token transformations; useful dependencies are learned through the native prediction objective. The adjacent prefixes $\mathbf{P}_{i-1}$ and $\mathbf{P}_i$ exclude and fully include the current increment, respectively. We associate the token with a centered transform,
\begin{equation}
    \mathbf{M}_i
    =\mathbf{P}_{i-1}\exp\!\left(\tfrac12\mathbf{A}_i\right),
    \label{eq:atrope_midpoint}
\end{equation}
which also satisfies $\mathbf{M}_i=\mathbf{P}_i\exp(-\tfrac12\mathbf{A}_i)$. Traversing half of the increment from either adjacent prefix gives the same operator, placing the token symmetrically on its own learned feature-transform segment.

\paragraph{Gated token update.}
To incorporate this prefix context without replacing the native token, we apply a residual update:
\begin{equation}
    \widehat{\mathbf{h}}_i
    =\mathbf{h}_i+\beta_i\bigl(\mathbf{M}_i\mathbf{h}_i-\mathbf{h}_i\bigr),
    \label{eq:atrope_token}
\end{equation}
where $\beta_i=s_h\sigma\bigl(b_h(\mathbf{h}_i)+b_a(\mathbf{u}_i)+b_{\tau(\mathbf{e}_{\tau})\bigr)}$ controls the contribution of the transported features; where $\sigma$ is the sigmoid, $b_h$ is a layer-normalized scalar projection, and $b_a$ and $b_{\tau}$ are scalar affine maps. The scale $s_h\in[0,s_{\max}]$ controls the residual
amplitude, with fixed bound $s_{\max}>0$. Integrations that omit a conditioning signal set its term to zero. The updated tokens enter the native decoder with its original attention mask. Unlike the underlying operators, the residual mixture is not required to preserve norms.

Ordered transport provides prefix-conditioned content, but its effect on attention remains mediated by the query and key projections. For backbones with rotary attention, we introduce a separate action-conditioned interface after these projections. This directly controls local matching without another prefix scan.

Let $\mathbf{q}_i^{(\ell)},\mathbf{k}_i^{(\ell)}\in\mathbb{R}^{d}$ be the query and key after native projection and normalization at layer $\ell$, where $d$ is the attention-head width. Let $\mathbf{R}_i\in\mathbb{R}^{d\times d}$ be the native RoPE operator. We instantiate the generator construction in Eq.~(\ref{eq:atrope_generator}) at width $d$ with parameters separate from the token branch. Exponentiating the resulting generator gives the local operator $\mathbf{U}_i^{\mathrm{qk}}\in\mathbb{R}^{d\times d}$.

\paragraph{Post-RoPE modulation.}
We form the local residual operator $\mathbf{D}_i^{(\ell)}=\mathbf{I}_d+\alpha_i^{(\ell)}
(\mathbf{U}_i^{\mathrm{qk}}-\mathbf{I}_d)$, where $\mathbf{I}_d$ is the
$d\times d$ identity matrix and $\alpha_i^{(\ell)}$ is a scalar gate.
For either the query or the key, denoted by $\mathbf{z}_i^{(\ell)}$, we apply
\begin{equation}
    \widehat{\mathbf{z}}_i^{(\ell)}
    =\mathbf{D}_i^{(\ell)}\mathbf{R}_i\mathbf{z}_i^{(\ell)}.
    \label{eq:atrope_qk}
\end{equation}
The gate $\alpha_i^{(\ell)}=\lambda_{\ell}\sigma\bigl(g_a(\mathbf{u}_i)+g_{\tau}(\mathbf{e}_{\tau})\bigr)$ conditions the correction on the local action and refinement time, with scalar affine maps $g_a$ and $g_{\tau}$. The layer scale is bounded by the parameterization
$\lambda_{\ell}=\lambda_{\max}\sigma(\rho_{\ell})$, where $\rho_{\ell}$ is learned and $\lambda_{\max}>0$ is a fixed upper bound. The query and key share both the local operator and the gate.
\paragraph{Action-conditioned matching.}
Substituting Eq.~(\ref{eq:atrope_qk}) into the attention score gives the
unmasked action-to-action logit
\begin{equation}
    s_{ij}^{(\ell)}
    =\frac{1}{\sqrt{d}}\,
    (\mathbf{q}_i^{(\ell)})^{\top}
    \mathbf{R}_i^{\top}
    (\mathbf{D}_i^{(\ell)})^{\top}
    \mathbf{D}_j^{(\ell)}\mathbf{R}_j\mathbf{k}_j^{(\ell)},
    \label{eq:atrope_score}
\end{equation}
where $i$ and $j$ index the query and key action positions.
The inserted factor $(\mathbf{D}_i^{(\ell)})^{\top}\mathbf{D}_j^{(\ell)}$ introduces direct dependence on the actions being compared, while prefix dependence remains in the transported content. The Q/K module does not directly modify values, masks, or the softmax operation. Because the residual operators need not be orthogonal, the correction can affect magnitude as well as direction, rather than only phase.

\textbf{Evaluated interfaces.}
In both VLA integrations, operator coefficients additionally use
observation context ($b_c=1$), while prefix-derived query tokens are
disabled ($b_f=0$); the decoder suffix contains exactly $H$ action tokens.
Token transport uses 512 channels, $p=4$, and $K=4$ shared generators;
local Q/K modulation is used only in WAMs.
The profiled Fast-WAM configuration uses the same token settings and
$p=4$, $K=8$ for its 128-channel-per-head Q/K branches.
At every refinement step, the prefixes restart from $P_0=I_D$ using
the updated candidates, while all action positions remain jointly refined.
Appendix~B.2 specifies the gate and conditioning settings. The corresponding VLA and WAM inference procedures are summarized in Algorithm 1-2.

\begingroup
\captionsetup[figure]{hypcap=false}
\captionsetup[algorithm]{hypcap=false}
\begin{figure}[t]
\centering

\begin{minipage}[t]{0.485\linewidth}
\vspace{0pt}
\begin{algorithm}[H]
\caption{AT-RoPE: VLA}
\label{alg:atrope-vla}
\fontsize{8.6}{12}\selectfont
\begin{algorithmic}[1]
\Require Observation $o$, initial $u^{(0)}$;
\Statex \hspace{\algorithmicindent}
    $N$ Euler updates; mode flags $b_c,b_f$
\Ensure Normalized action chunk $u^{(N)}$

\State $(Z,m,\mathcal K)\gets\Call{Prefill}{o}$
\State $\kappa\gets\Call{ContextCoeff}{Z,m;b_c}$
\For{$n=0,\ldots,N-1$}
    \State $\tau_n\gets 1-n/N$
    \State $h\gets\Call{ActionProj}{u^{(n)}}$
    \State $(A_{1:H},\beta_{1:H})\gets
        \Call{TokenParams}{h,u^{(n)},\kappa}$
    \State $P_0\gets I_D$
    \For{$i=1,\ldots,H$}
        \State $M_i\gets P_{i-1}\exp(A_i/2)$
        \State $\hat h_i\gets
            h_i+\beta_i(M_i h_i-h_i)$
        \State $P_i\gets P_{i-1}\exp(A_i)$
    \EndFor
    \State $F\gets\Call{FutureQueries}{P_{1:H};b_f}$
    \State $e_{\tau_n}\gets\Call{TimeMLP}{\tau_n}$
    \State $z\gets
        \Call{CachedSuffix}
        {[F;\hat h_{1:H}],e_{\tau_n},\mathcal K,m}$
    \State $u^{(n+1)}\gets
        u^{(n)}-\Call{ActionHead}{z_{\mathrm{act}}}/N$
\EndFor
\State \Return $u^{(N)}$

\end{algorithmic}
\end{algorithm}
\end{minipage}\hfill%
\begin{minipage}[t]{0.485\linewidth}
\vspace{0pt}
\begin{algorithm}[H]
\caption{AT-RoPE: WAM}
\label{alg:atrope-wam}
\fontsize{8.6}{12}\selectfont
\begin{algorithmic}[1]
\Require Observation $o$, initial $u^{(0)}$;
\Statex \hspace{\algorithmicindent}
    context $\mathcal C$,
    schedule $\mathcal T=\{(\tau_n,\Delta_n)\}_{n=0}^{N-1}$
\Ensure Normalized action chunk $u^{(N)}$

\State $(h^v,e^v)\gets
    \Call{VideoEmbed}{\mathrm{VAE}(o),0,\mathcal C}$
\For{$\ell=1,\ldots,L$}
    \State $(h^v,\mathcal K_\ell)\gets
        \Call{VideoCache}{h^v,e^v,\ell}$
\EndFor
\For{$n=0,\ldots,N-1$}
    \State $(h,e_{\tau_n})\gets
        \Call{Embed}{u^{(n)},\tau_n,\mathcal C}$
    \State $h\gets
        \Call{Prefix}{h,u^{(n)},e_{\tau_n}}$
    \For{$\ell=1,\ldots,L$}
        \State $(Q,K,V)\gets\Call{ActionQKV}{h,\ell}$
        \State $(\bar Q,\bar K)\gets\Call{RoPE}{Q,K}$
        \State $D_{1:H}^{(\ell)}\gets
            \Call{LocalParams}{u^{(n)},e_{\tau_n},\ell}$
        \State $[\hat q_i,\hat k_i]\gets
            D_i^{(\ell)}[\bar q_i,\bar k_i]\quad\forall i$
        \State $O\gets
            \Call{CachedAttn}{\hat Q,\hat K,V,\mathcal K_\ell}$
        \State $h\gets\Call{ActionPost}{h,O,\ell}$
    \EndFor
    \State $u^{(n+1)}\gets
        \Call{Step}
        {u^{(n)},\textsc{Head}(h),\tau_n,\Delta_n}$
\EndFor
\State \Return $u^{(N)}$

\end{algorithmic}
\end{algorithm}
\end{minipage}

\end{figure}
\endgroup
\begingroup
\setlength{\abovecaptionskip}{4pt}
\setlength{\belowcaptionskip}{4pt}
\setlength{\emergencystretch}{1em}
\providecommand{\ATRoPERetrainingGraphic}{%
  \includegraphics[width=\linewidth]{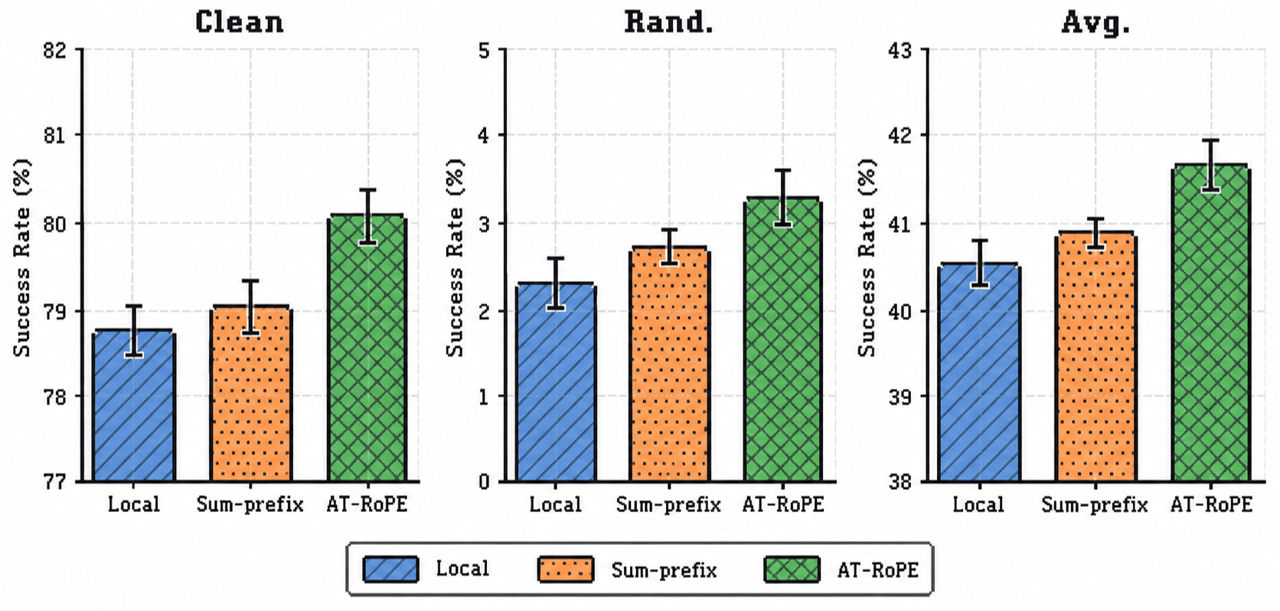}%
}

\section{Experiments}
\label{sec:experiments}

\subsection{Experimental Setups}
\label{sec:experiment_setup}

\paragraph{Baselines.}
We evaluate AT-RoPE on four backbones spanning two action-generation
paradigms: StarVLA-PIv3 and $\pi_{0.5}$ for VLA, and Fast-WAM and OpenWAM
for WAM. For VLA backbones, AT-RoPE is integrated into the action expert.
For WAM backbones, it is introduced into both the video- and
action-generation branches while retaining the original world-modeling
branch and joint video-action objective.

\paragraph{Evaluation benchmarks.}
We evaluate AT-RoPE on robotic manipulation benchmarks spanning two categories:
(1) \textbf{standard manipulation benchmarks}, including LIBERO~\cite{liu2023libero} and RoboTwin~2.0~\cite{chen2025robotwin}, which evaluate in-distribution task execution and action generation performance; and
(2) \textbf{robustness-oriented benchmarks}, including LIBERO-Pro~\cite{zhou2025liberopro}, which evaluates performance under targeted perturbations and distribution shifts.
Additional evaluations on LIBERO-Plus~\cite{Fei_2026_CVPR} are provided in Appendix~\ref{app:libero_plus_details}.

\paragraph{Computational cost.}
 On one A100-SXM4-80GB with batch size one, ten denoising steps, BF16 backbone and FP32 operator computation, complete queries take 216\,ms and 69.9\,ms, respectively, including operator and prefix recomputation ($H=16$ and $H=10$). Fast-WAM uses parallel prefix scanning; $\pi_{0.5}$ uses sequential scanning. The matched Fast-WAM training comparison adds 33 minutes and 1.80\,GiB of peak reserved memory per device. Appendices~\ref{app:computational_cost}-~\ref{app:scan_scaling} provide the measurement protocol and cost breakdown.

\subsection{Evaluation Results on LIBERO and LIBERO-Pro}
\label{sec:main_results}
\label{sec:generalization_results}

\paragraph{Performance across VLA and WAM backbones.}
Tables~\ref{tab:libero_main} and~\ref{tab:libero_pro} examine standard-task
performance and perturbation robustness, respectively. AT-RoPE improves
average success on standard LIBERO for all four evaluated backbones,
covering both VLA and WAM policies. Since each paired comparison retains
the native training objective and configuration, the improvements support
explicit action-conditioned structure as a complement to both paradigms,
rather than an alternative source of world-modeling supervision.

\begin{table}[!htbp]
\centering
\caption{\textbf{Performance comparison on LIBERO.}
Success rates (\%).
The best and second-best results within each paradigm are
shown in bold and underline, respectively.}
\label{tab:libero_main}

\begingroup
\footnotesize
\setlength{\tabcolsep}{2.0pt}
\renewcommand{\arraystretch}{1.08}

\begin{tabularx}{\linewidth}{@{}>{\raggedright\arraybackslash}Xrrrrr@{\hspace{9pt}}>{\raggedright\arraybackslash}Xrrrrr@{}}
\toprule

\multicolumn{6}{c}{\textbf{VLA}}
&
\multicolumn{6}{c}{\textbf{WAM}}
\\
\cmidrule(lr){1-6}
\cmidrule(lr){7-12}

\textbf{Method}
& \textbf{Spat.}
& \textbf{Obj.}
& \textbf{Goal}
& \textbf{Long}
& \textbf{Avg.}
&
\textbf{Method}
& \textbf{Spat.}
& \textbf{Obj.}
& \textbf{Goal}
& \textbf{Long}
& \textbf{Avg.}
\\
\midrule

StarVLA~\citeyearpar{community2026starvla}
& 97.8 & 98.6 & 96.2 & 93.8 & 96.6
&
Motus~\citeyearpar{Bi_2026_CVPR}
& 96.8 & \underline{99.8} & 96.6 & 97.6 & 97.7
\\

GR00T-N1.6~\citeyearpar{bjorck2025grootn1}
& 97.7 & 98.5 & 97.5 & 94.4 & 97.0
&
ImageWAM~\citeyearpar{zhang2026imagewam}
& 97.2 & 99.2 & 98.8 & 98.4 & 98.4
\\

OpenVLA-OFT~\citeyearpar{KimM1-RSS-25}
& 97.6 & 98.4 & 97.9 & 94.5 & 97.1
&
LingBot-VA~\citeyearpar{LiL-RSS-26}
& 98.5 & 99.6 & 97.2 & \underline{98.5} & 98.5
\\

X-VLA~\citeyearpar{zheng2026xvla}
& 98.2 & 98.6 & 97.8 & \textbf{97.6} & 98.1
&
DiT4DiT~\citeyearpar{ma2026dit4dit}
& -- & -- & -- & -- & 98.6
\\

ABot-M0~\citeyearpar{yang2026abot}
& \underline{98.8}
& \textbf{99.8}
& \underline{99.0}
& 96.6
& \underline{98.6}
&
Being-H0.7~\citeyearpar{beingbeyond2026beingh07}
& -- & -- & -- & -- & 99.2
\\

Being-H0.5~\citeyearpar{beingbeyond2026beingh05}
& \textbf{99.2}
& \underline{99.6}
& \textbf{99.4}
& \underline{97.4}
& \textbf{98.9}
&
ABot-M0.5~\citeyearpar{chen2026abotm05}
& \textbf{100.0}
& \underline{99.8}
& \underline{99.4}
& 98.4
& \textbf{99.4}
\\

$\pi_{0.5}$~\citeyearpar{pmlr-v305-black25a}
& \underline{98.8}
& 98.2
& 98.0
& 92.4
& 96.9
&
OpenWAM-$\alpha$~\citeyearpar{wang2026openwam}
& \underline{99.6}
& 99.6
& \textbf{99.8}
& 98.2
& \underline{99.3}
\\

StarVLA-$\pi$~\citeyearpar{community2026starvla}
& 98.2
& 99.2
& 95.6
& 88.4
& 95.4
&
Fast-WAM~\citeyearpar{yuan2026fastwam}
& 98.2
& \textbf{100.0}
& 97.0
& 95.2
& 97.6
\\

\midrule
\multicolumn{12}{c}{\textbf{With AT-RoPE (ours)}} \\
\midrule

$\pi_{0.5}$
& \underline{98.8}
& 99.4
& 97.2
& 94.2
& 97.4
&
Fast-WAM
& 98.2
& \textbf{100.0}
& 99.0
& 97.2
& 98.6
\\

StarVLA-$\pi$
& 98.2
& 98.6
& 98.4
& 93.8
& 97.3
&
OpenWAM-$\alpha$
& \underline{99.6}
& 99.4
& \textbf{99.8}
& \textbf{98.6}
& \textbf{99.4}
\\

\bottomrule
\end{tabularx}

\endgroup
\end{table}

\begin{table}[!htbp]
\noindent\textbf{Robustness on LIBERO-Pro.}
LIBERO-Pro evaluates robustness under targeted perturbations covering
position, object, language, task, and environment variations.
\par
\smallskip
\begin{minipage}[t]{0.54\linewidth}\vspace{0pt}
\setlength{\emergencystretch}{1em}
\noindent
AT-RoPE improves the reported average performance for both backbones.
For $\pi_{0.5}$, the average success rate increases from 53.2\% to 59.4\%,
with particularly large gains under position/swap and task perturbations,
although object robustness decreases from 96.0\% to 87.0\%.
For Fast-WAM, the average increases from 40.9\% to 45.9\%, with improvements
under all five reported perturbation types. These results indicate that
the benefits of AT-RoPE extend beyond the standard LIBERO setting,
while the magnitude of the gain depends on the backbone and perturbation type.
\end{minipage}\hfill%
\begin{minipage}[t]{0.43\linewidth}\vspace{0pt}
\centering
\setlength{\abovecaptionskip}{0pt}
\setlength{\belowcaptionskip}{4pt}

\caption{\textbf{LIBERO-Pro robustness.}}
\label{tab:libero_pro}

\small
\setlength{\tabcolsep}{2.5pt}
\renewcommand{\arraystretch}{1.12}

\begin{tabular*}{\linewidth}{@{\extracolsep{\fill}}lrrrr@{}}
\toprule
& \multicolumn{2}{c}{$\pi_{0.5}$}
& \multicolumn{2}{c}{\textbf{Fast-WAM}} \\
\cmidrule(lr){2-3}
\cmidrule(lr){4-5}
\textbf{Perturb.}
& \textbf{Base} & \textbf{Ours}
& \textbf{Base} & \textbf{Ours} \\
\midrule
Pos./Swap
& 20.8 & \textbf{28.7}
& 0.4 & \textbf{4.0} \\
Object
& \textbf{96.0} & 87.0
& 74.5 & \textbf{80.0} \\
Lang./Sem.
& 95.8 & \textbf{96.0}
& 95.1 & \textbf{97.7} \\
Task
& 0.8 & \textbf{26.4}
& 4.5 & \textbf{4.8} \\
Env.
& 52.8 & \textbf{58.8}
& 30.1 & \textbf{43.1} \\
\midrule
\textbf{Avg.}
& 53.2 & \textbf{59.4}
& 40.9 & \textbf{45.9} \\
\bottomrule
\end{tabular*}
\end{minipage}
\end{table}

\paragraph{Long-horizon execution and perturbation robustness.}
Table~\ref{tab:libero_main} shows consistent improvements on
LIBERO-Long across all four backbones while maintaining comparable
performance on the Spatial suite.
To assess the stability of the main results, we further
evaluate each AT-RoPE configuration over five runs on both LIBERO
. The long-horizon gains persist across all five runs, and
benchmark-average standard deviations across the two benchmarks
range from 0.06 to 0.30 percentage points.
Appendix~\ref{app:run_variability} reports the detailed suite- and condition-specific
means and sample standard deviations, together with 95\% confidence
intervals for the run-level benchmark means.

LIBERO-Pro further distinguishes task proficiency from robustness: the ranking of Fast-WAM and $\pi_{0.5}$ reverses under perturbations (Table~\ref{tab:libero_pro}), showing that stronger standard-task performance does not necessarily imply better generalization. Both backbones benefit from AT-RoPE without adaptation, suggesting that action-conditioned structure remains useful when evaluation conditions change.
Its effect nevertheless depends on the underlying policy and perturbation type, as illustrated by the object-related regression for $\pi_{0.5}$.

\subsection{Evaluation Results on RoboTwin 2.0}
\label{sec:robotwin_results}

\paragraph{Clean2Random evaluations.}
Table~\ref{tab:robotwin_main} examines whether the improvements extend to
bimanual manipulation and randomized scenes using policies trained only
on clean demonstrations. AT-RoPE improves both clean- and randomized-scene
success for every paired backbone. The benefit is therefore not obtained
by trading performance in one condition for the other. It also appears
at markedly different baseline performance levels: OpenWAM-$\alpha$
remains the strongest listed WAM after integration, reaching 69.9\%
average success, while the lower-performing StarVLA and Fast-WAM policies
also improve. This cross-backbone pattern supports the applicability of
the same action-conditioning design to the evaluated bimanual policies.

\begin{table}[!htbp]
\centering
\caption{
    \textbf{RoboTwin 2.0 clean-to-random evaluation.}
    Success rates (\%). The lower block reports AT-RoPE applied to
    the named backbones. Bold and underline denote the best and
    second-best displayed values within each paradigm.
}
\label{tab:robotwin_main}

\begingroup
\small
\setlength{\tabcolsep}{4pt}
\renewcommand{\arraystretch}{1.10}

\begin{tabularx}{\linewidth}{
    @{}>{\raggedright\arraybackslash}Xrrr@{\hspace{12pt}}>{\raggedright\arraybackslash}Xrrr@{}
}
\toprule

\multicolumn{4}{c}{\textbf{VLA}}
& \multicolumn{4}{c}{\textbf{WAM}} \\

\cmidrule(lr){1-4}
\cmidrule(lr){5-8}

\textbf{Method}
& \textbf{Clean}
& \textbf{Rand.}
& \textbf{Avg.}
& \textbf{Method}
& \textbf{Clean}
& \textbf{Rand.}
& \textbf{Avg.} \\

\midrule

StarVLA
& 46.5 & 3.2 & 24.9
& AHA-WAM
& 64.3 & 3.2 & 33.8 \\

GR00T-N1.7
& 43.6 & 20.7 & 32.2
& Fast-WAM
& 77.8 & 1.9 & 39.9 \\

X-VLA
& 68.0 & 20.9 & 44.5
& X-WAM
& 70.0 & 25.8 & 47.9 \\

Spatial Forcing
& \textbf{77.2} & 26.7 & 52.0
& 4D-WAM
& 81.5 & 41.8 & 61.7 \\

$\pi_{0.5}$
& 70.7 & \underline{46.0} & \underline{58.4}
& OpenWAM-$\alpha$
& \underline{89.4} & \underline{48.7} & \underline{69.0} \\

\midrule
\multicolumn{8}{c}{\textbf{With AT-RoPE (ours)}} \\
\midrule

StarVLA
& 47.8 & 4.4 & 26.1
& Fast-WAM
& 80.1 & 3.3 & 41.7 \\

$\pi_{0.5}$
& \underline{72.1} & \textbf{46.8} & \textbf{59.5}
& OpenWAM-$\alpha$
& \textbf{90.5} & \textbf{49.4} & \textbf{69.9} \\

\bottomrule
\end{tabularx}
\endgroup
\end{table}

The clean and randomized columns nevertheless capture distinct aspects
of performance. Fast-WAM with AT-RoPE reaches 80.1\% success in clean
scenes but only 3.3\% in randomized scenes, so its average improvement
should not be interpreted as resolving clean-to-random generalization.
The paired gains show that explicit action structure can improve an
existing policy under both conditions, while the remaining gap identifies
robustness to scene variation as an important unresolved challenge in
this evaluation. Appendix~\ref{app:run_variability} reports five-run means and standard deviations for all four AT-RoPE configurations, with gains over the reported
baseline references retained in both conditions.

\providecommand{\ATRoPEFinishWrap}{%
  \par
  \ifnum\value{WF@wrappedlines}>1\relax
    \vspace{\dimexpr\numexpr\value{WF@wrappedlines}-1\relax\baselineskip\relax}%
  \fi
  \WFclear
}

\subsection{Ablation Study and Additional analyses}
\label{sec:at_rope_ablations}

All prefix variants retain local Q/K modulation. The token transform is
$M_i=P_{i-1}\exp(A_i/2)$, with $A_i$ defined in the method.
Local sets $P_{i-1}=I$; Sum-prefix uses
$P_{i-1}=\exp(\sum_{k=1}^{i-1}A_k)$; and AT-RoPE uses
$P_{i-1}=\exp(A_1)\cdots\exp(A_{i-1})$.

\ATRoPEFinishWrap
\begin{table}[!htbp]
    \centering
    \caption{\textbf{Ablations of prefix composition and the two pathways.}
    Success rates (\%).}
    \label{tab:at_rope_ablations}
    \setlength{\tabcolsep}{3pt}
    \begin{tabular*}{\textwidth}{@{\extracolsep{\fill}}lrrr@{\hspace{18pt}}ccrrr@{}}
        \toprule
        \multicolumn{4}{c}{\textbf{(a) Prefix composition}}
        & \multicolumn{5}{c}{\textbf{(b) Two pathways}} \\
        \cmidrule(lr){1-4}\cmidrule(lr){5-9}
        Prefix & Clean & Rand. & Avg.
        & Token & Q/K & Clean & Rand. & Avg. \\
        \midrule
        Local & 78.7 & 2.3 & 40.5
        & $\times$ & $\times$ & 77.8 & 1.9 & 39.9 \\
        Sum-prefix & 79.1 & 2.7 & 40.9
        & $\checkmark$ & $\times$ & 79.3 & 2.7 & 41.0 \\
        & & &
        & $\times$ & $\checkmark$ & 78.5 & 2.4 & 40.5 \\
        \cmidrule(lr){1-4}\cmidrule(lr){5-9}
        \textbf{AT-RoPE (full)} & \textbf{80.1} & \textbf{3.3} & \textbf{41.7}
        & $\checkmark$ & $\checkmark$ & \textbf{80.1} & \textbf{3.3} & \textbf{41.7} \\
        \bottomrule
    \end{tabular*}
\end{table}

\noindent\textbf{Effect of prefix composition.}
Table~\ref{tab:at_rope_ablations}~(a) separates the
benefit of prefix information from that of its composition
rule. Sum-prefix improves over Local, but does not recover
the full result. AT-RoPE improves both clean and randomized
success, supporting ordered composition over the tested
prefix summary. The backbone remains sequence-aware in all
variants; the comparison concerns the added composition
rule, not the presence or absence of positional information.

\noindent\textbf{Contribution of the two pathways.}
Table~\ref{tab:at_rope_ablations}~(b) separates ordered
token transport from local post-RoPE Q/K modulation.
Token-only provides the larger standalone gain, but
neither individual pathway recovers the full result.
Their combination improves both clean and randomized
success over either single-pathway variant. This comparison
is consistent with their distinct intervention points:
token transport organizes the representation entering the decoder,
whereas local Q/K modulation directly adjusts its subsequent
attention matching.

\ATRoPEFinishWrap
\Needspace{15\baselineskip}
\begin{wrapfigure}{r}{0.48\textwidth}
\centering

            \includegraphics[width=\linewidth]{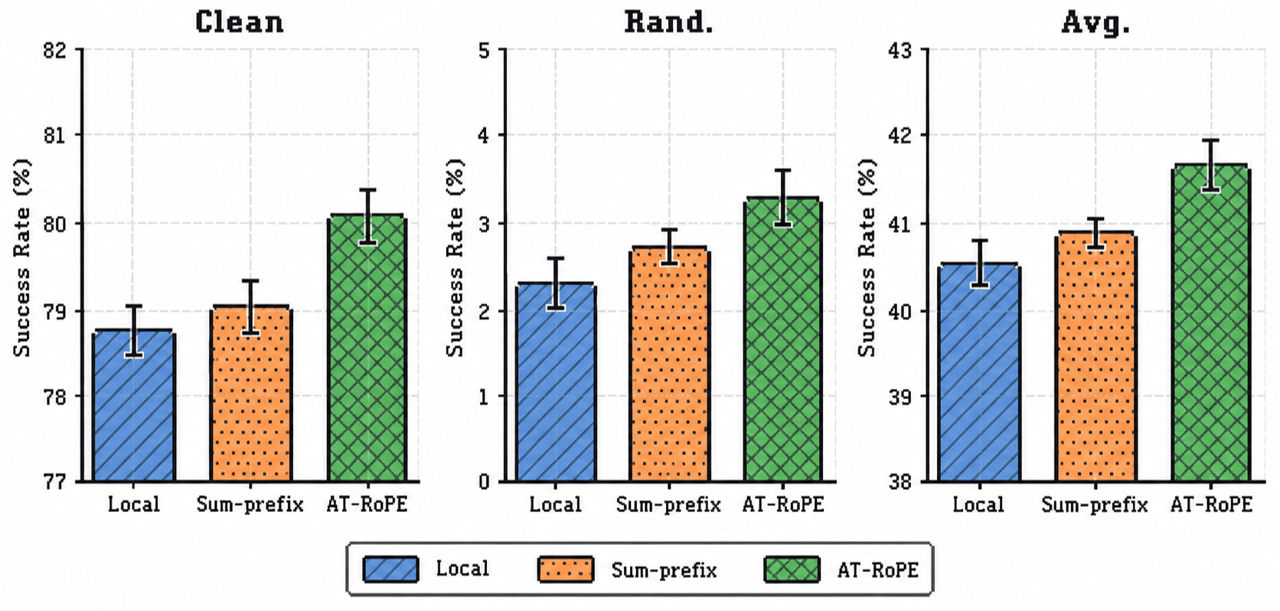}

        \caption{\textbf{Stability across retraining runs.}
        Mean success rates with $\pm1$ sample standard deviation
        over five retraining runs.}
        \label{fig:at_rope_prefix_retraining}
\end{wrapfigure}

\noindent\textbf{Stability across retraining runs.}
To examine whether the gains in Table~\ref{tab:at_rope_ablations}~(a)
are robust to training variation rather than driven by a particular
optimization trajectory, Figure~\ref{fig:at_rope_prefix_retraining}
reports mean success rates and $\pm1$ sample standard deviation over
five independent retraining runs per variant. AT-RoPE retains the
highest mean performance under both clean and randomized evaluation,
reaching 41.66\% average success compared with 40.87\% for Sum-prefix
and 40.53\% for Local. 

\textbf{Additional controls.}
Under matched Fast-WAM data and training settings, AT-RoPE exceeds
CoPE, CARoPE, LieRE, and SoPE adaptations by 9.45-23.20 percentage
points in LIBERO average success (Appendix~\ref{app:encoding_comparisons}).
It also exceeds Prefix-GRU, shared-prefix readout, and reverse-prefix
transport in both RoboTwin conditions (Appendix~\ref{app:prefix_controls}), supporting
direct transport and forward composition beyond providing prefix context. 

\textbf{Correction and demonstration sensitivity.}
Across 900 RoboTwin cases per model, perturbing the first 25\% of the
candidate chunk at denoising step five of ten gives 99.642\% normalized
prefix recovery with AT-RoPE versus 99.630\% without it (Appendix~\ref{app:prefix_recovery}).
In a separate demonstration-variation comparison with 500 trials per
configuration, success changes from 81.0\% to 80.2\% with AT-RoPE and
from 78.8\% to 77.4\% for the baseline (Appendix~\ref{app:demonstration_variation}), retaining
AT-RoPE's advantage under the tested variation.

\textbf{Aggregate smoothness.}
Across 400 trajectories in total, AT-RoPE lowers suite-level mean
curvature in all four LIBERO suites
(Table~\ref{tab:smoothness}).
The equal-suite mean relative reductions are 23.16\% for curvature
and 8.85\% for the high-frequency (HF) energy ratio.
The HF energy ratio decreases in three suites and remains nearly
unchanged on Long ($0.8572\%\rightarrow0.8612\%$), alongside
an 18.01\% reduction in curvature.

\begin{table}[!htbp]
\centering
\small

\caption{
Aggregate smoothness over 400 trajectories across the four
LIBERO suites. Lower curvature and high-frequency (HF) energy
ratio are better. Rel.\ red.\ denotes the relative reduction
from the baseline (\%).
}
\label{tab:smoothness}

\setlength{\tabcolsep}{4pt}
\renewcommand{\arraystretch}{1.18}

\begin{tabular*}{\linewidth}{
    @{\extracolsep{\fill}}lrrrrrr@{}
}
\toprule

    & \multicolumn{3}{c}{
        \textbf{Mean curvature} ($\mathrm{m}^{-1}$)
      }
    & \multicolumn{3}{c}{
        \textbf{HF energy ratio} (\%)
      } \\

\cmidrule(lr){2-4}
\cmidrule(l){5-7}

\textbf{Suite}
    & Baseline
    & \textbf{AT-RoPE}
    & Rel.\ red.
    & Baseline
    & \textbf{AT-RoPE}
    & Rel.\ red. \\

\midrule

Object
    & 68.879
    & \textbf{29.181}
    & \textbf{57.63}
    & 0.2897
    & \textbf{0.2298}
    & \textbf{20.68} \\

Spatial
    & 123.900
    & \textbf{115.257}
    & \textbf{6.98}
    & 2.0176
    & \textbf{1.9127}
    & \textbf{5.20} \\

Goal
    & 96.389
    & \textbf{86.750}
    & \textbf{10.00}
    & 1.1537
    & \textbf{1.0383}
    & \textbf{10.00} \\

Long
    & 50.353
    & \textbf{41.284}
    & \textbf{18.01}
    & 0.8572
    & 0.8612
    & $-0.47$ \\

\bottomrule
\end{tabular*}
\end{table}

\ATRoPEFinishWrap

\subsection{Real-World Experiments}
\label{sec:real_world}

We evaluate AT-RoPE on three real-world tasks using a Franka Research~3 (FR3) arm with an XHand dexterous hand and an AgileX PiPER arm.
We compare $\pi_{0.5}$ with and without AT-RoPE on \emph{object packing} and \emph{cylinder insertion}, and Fast-WAM with and without AT-RoPE on \emph{dynamic object manipulation}.
The task-success evaluation in Figure~\ref{fig:real_world_success_rates} uses 20 trials per method and task.
The tasks require sequentially packing four objects, inserting three differently sized cylinders into matching holes, and grasping a banana moving on a conveyor belt, respectively.

\ATRoPEFinishWrap
\Needspace{18\baselineskip}
\begin{wrapfigure}[17]{r}{0.48\textwidth}
    \centering
    \setlength{\abovecaptionskip}{2pt}
    \setlength{\belowcaptionskip}{2pt}
    \includegraphics[width=\linewidth]{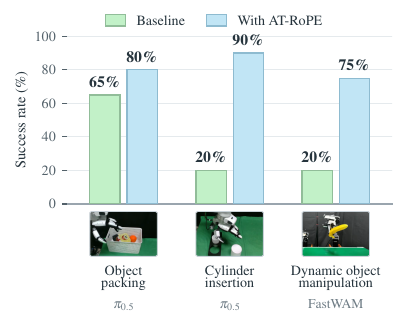}
    \caption{\textbf{Real-world task success rates.}}
    \label{fig:real_world_success_rates}
\end{wrapfigure}

\paragraph{Success across tasks.}
AT-RoPE increases object-packing success from 65\% to 80\%, supporting a shared policy's generalization across multiple target objects, and dynamic-object-manipulation success from 20\% to 75\%, where grasp timing must track target motion.

\paragraph{Precision-sensitive cylinder insertion.}
Cylinder insertion shows the largest gain, from 20\% to 90\% success.
Its tighter positional and angular requirements make coordination during grasping, transfer, insertion, and release particularly important.
In a separate matched recording study, we hold initial object arrangements and execution settings fixed and analyze timestamp-aligned robot feedback.
Mean high-frequency ($>2$\,Hz) end-effector velocity RMS decreases from 8.01 to 7.06\,mm/s (11.9\%), while its non-DC energy fraction falls from 2.46\% to 1.37\% (44.0\%).
An equal-duration initial 20-s comparison gives a 17.5\% RMS reduction at similar mean speeds (50.27 versus 49.05\,mm/s).
Executions with tipping followed by incomplete recovery or insertion decrease from 70\% to 10\%.
Matched videos show more reliable task progression and, in a successful pair, earlier release after final placement.
Appendices~\ref{app:cylinder_matched}-\ref{app:cylinder_behavior} provide the acquisition protocol, quantitative results, and paired execution sequences (Figures~\ref{fig:cylinder_motion}-\ref{fig:cylinder_behavior}).

\endgroup

\section{Conclusion}
In this work, we investigate how candidate-action context shapes generative robot policies and reveal that preceding candidate actions provide predictive context for later action generation. Motivated by this finding, we introduce AT-RoPE, which explicitly models such dependencies by composing action-conditioned transformations in execution order. Across VLA and WAM backbones, AT-RoPE consistently improves benchmark-average success, zero-shot robustness, and real-world manipulation performance.

\addtolength{\bibsep}{-2pt}

\clearpage
\beginappendix

\section{Related Work}
\label{app:related_work}

\paragraph{Vision-Language-Action Models.}
Language models have been increasingly adopted in robotics,
from high-level task coordination among heterogeneous robots
in dynamic environments to low-level action generation for robotic manipulation~\cite{yu2026dynahmrcdecentralizedheterogeneousmultirobot}.
At the control level, Vision-Language-Action (VLA) models
have demonstrated strong control and generalization capabilities
\cite{zitkovich2023rt2,kim2024openvla,black2024pi0,pmlr-v305-black25a,
bjorck2025grootn1,bu2025agibotworld,shukor2025smolvla,
geminirobotics2025,liu2024rdt1b,wen2025dexvla,zou2026vlastemlightweightsafetymechanism,gao2026driftingvla}. These methods typically adapt pretrained vision-language models
and action heads using action trajectories from expert demonstrations,
enabling the policy to generate robot actions conditioned on
visual observations and language instructions.
Beyond autoregressive action prediction, an increasing number of recent methods adopt diffusion- or flow-matching-based action heads,
where noisy action tokens or action trajectories are progressively denoised or updated through velocity prediction to produce continuous action chunks
\cite{black2024pi0,pmlr-v305-black25a,liu2024rdt1b,
wen2025dexvla,yu2024ldp,li2026parkflow}.
These models are already able to learn temporal dependencies among actions through action self-attention, cross-attention, and the denoising process.
However, such dependencies are primarily learned implicitly through content representations, while actions themselves are less commonly used as structured conditions that explicitly determine how action representations are transformed and matched.

\paragraph{World-Action Models.}
More recently, a growing body of work has explored World-Action Models (WAMs), which leverage dynamic knowledge learned through video generation and world modeling for robotic manipulation
\cite{du2023universalpolicy,wu2023gr1,zhou2024robodreamer,
bharadhwaj2024gen2act,feng2025vidar,cheang2024gr2,
jang2025dreamgen,zhao2025cotvla,zheng2025flare,zhang2025dreamvla,geng_trajwam}.
These methods typically model environment changes induced by actions through future visual prediction, joint video-action modeling, or latent world representation learning,
and further use such dynamic representations to support action prediction
\cite{pai2025mimicvideo,liang2025videogenerators,
zhu2025uwm,LiL-RSS-26,ye2026worldactionmodels,
Bi_2026_CVPR,won2025dualstream,cen2025rynnvla,
zhou2025act2goal,kim2026cosmospolicy,liao2025genieenvisioner,
hu2024vpp,li2025uva,yuan2026fastwam}.
Some WAMs also adopt diffusion- or flow-matching-based objectives to generate continuous action chunks,
allowing action dependencies to emerge progressively during generation and denoising
\cite{zhu2025uwm,pai2025mimicvideo,
LiL-RSS-26,Bi_2026_CVPR,won2025dualstream,
kim2026cosmospolicy,li2025uva}.
Therefore, although VLAs and WAMs obtain their representations from different sources,
both paradigms still rely primarily on content representations to learn action dependencies during action generation.
AT-RoPE is complementary to these approaches and can be integrated into both VLA and WAM action-generation backbones,
introducing an explicit action-conditioned relation pathway without changing the original training objective.

\paragraph{Rotary Position Embedding.}
Rotary Position Embedding (RoPE) encodes positional information
by applying position-dependent rotations to query and key
representations, thereby inducing relative positional relationships
directly within self-attention~\cite{su2021roformer}.
Recent studies have extended RoPE beyond one-dimensional
sequence positions to capture the intrinsic geometric structure
of visual tokens.
For instance, SoPE incorporates spherical coordinates to model
spatial locations and directional relationships~\cite{Yip_2026_CVPR},
while C$^{2}$RoPE integrates spatiotemporal positional indices
with spatially informed causal masking to preserve local spatial
continuity~\cite{ye2026c2ropecausalcontinuousrotary}.
With Transformer-based and diffusion-based architectures increasingly
adopted for continuous robot control, positional encoding also plays
an important role in organizing action tokens within temporally
ordered action chunks~\cite{black2024pi0,liu2024rdt1b,wen2025dexvla}.
However, positional proximity alone does not fully characterize
the relationship between robotic actions.
The same temporal offset between two action tokens may correspond
to substantially different state transitions depending on their
action content and the preceding execution history.
Standard RoPE determines its rotations from token positions and
therefore provides a content-independent notion of relative order,
without explicitly representing such action-dependent transitions.
In contrast, AT-RoPE augments the native positional structure with
action-conditioned transformations constructed from the current
action content and candidate execution order.
By composing these transformations sequentially, preceding candidate
actions explicitly participate in organizing subsequent token
representations, while a complementary local modulation pathway
further conditions post-RoPE query-key matching on the actions
being compared.
Thus, AT-RoPE retains the positional inductive bias of RoPE while
introducing an explicit mechanism for modeling action-dependent
relational structure.

\section{Implementation Details}
\label{app:implementation_details}

\paragraph{Training and integration protocol.}
\label{sec:implementation_details}
All models are initialized from their officially released pretrained checkpoints and trained on eight NVIDIA A100 GPUs. Apart from the added AT-RoPE modules, each paired baseline and AT-RoPE comparison retains the backbone's data-processing pipeline, optimizer, learning-rate schedule, number of training updates, native decoding schedule, and evaluation protocol. The additional configuration settings, numerical implementations, and profiling scopes are specified below.

\subsection{Operator Computation and Interfaces}
\label{app:operator_interfaces}

This section specifies the routines used in Algorithms~\ref{alg:atrope-vla} and~\ref{alg:atrope-wam}, distinguishing ordered token transport from local post-RoPE modulation and clarifying their conditioning inputs and inference scope.

\paragraph{Operator computation.}
The coefficient network applies layer normalization, an affine projection, and a fixed output scale to the current noisy action. The resulting coefficients combine learned skew-symmetric generators according to Eq.~(2), with generator parameters shared across action positions. Matrix exponentials and prefix products are evaluated blockwise over the selected feature channels, without materializing full-width matrices; untouched channels use identity transformations. The token and Q/K branches instantiate this construction at token width $D$ and attention-head width $d$, respectively, using separate generator parameters. Orthogonality applies to the exponentiated operators and their products, but is not imposed on the gated residual mappings.

\paragraph{Token interface.}
\textsc{TokenParams} returns the token generators $A_{1:H}$ and residual gates $\beta_{1:H}$. With additional context conditioning disabled, the coefficients follow the action-only map $c_i=f(u_i)$ and determine $A_i$ through Eq.~(2). \textsc{Prefix} implements Eqs.~(3)--(5): starting from $P_0=I_D$, it constructs the centered transform $M_i=P_{i-1}\exp(A_i/2)$, applies the gated token update, and accumulates $P_i=P_{i-1}\exp(A_i)$. This definition follows candidate execution order $i=1,\ldots,H$. At each refinement step, the generators and prefixes are recomputed from the current noisy action chunk, with the prefix initialized again to the identity. The execution-order prefix does not replace the native decoder attention mask; all action tokens remain jointly refined.

The recurrence specifies the ordered product, not a mandatory serial implementation. The profiled Fast-WAM inference path computes it with an order-preserving parallel scan; the profiled $\pi_{0.5}$ path uses a sequential scan. Section~\ref{app:scan_scaling} gives the implementation and numerical comparisons.

Conditioning terms not supplied by an integration are set to zero. In Algorithm~\ref{alg:atrope-vla}, refinement time is supplied to the native decoder through \textsc{TimeMLP}, rather than to \textsc{TokenParams}. The reported VLA token gate uses only the token-feature term, as specified in Section~\ref{app:backbone_settings}. Algorithm~\ref{alg:atrope-wam} additionally supplies the refinement-time embedding to \textsc{Prefix} and \textsc{LocalParams}.

\paragraph{Attention interface.}
\textsc{ActionQKV} denotes the native action-query, key, and value projections, including normalization preceding RoPE. Native RoPE is applied separately, producing $\bar q_i^{(\ell)}=R_iq_i^{(\ell)}$ and $\bar k_i^{(\ell)}=R_ik_i^{(\ell)}$. \textsc{LocalParams} returns
\[
D_i^{(\ell)}=I_d+\alpha_i^{(\ell)}(U_i^{qk}-I_d),
\]
which is applied to both the query and key at the same action position according to Eq.~(6). The query and key share the local operator and its gate. This interface performs no additional prefix scan: the action-side correction is conditioned on the local noisy action and refinement time, while ordered-prefix information enters through the transported token content.

\textsc{CachedAttn} combines the corrected action queries and keys, action values, and layer-specific visual K/V cache $\mathcal K_\ell$ under the native attention mask. Equation~(7) gives the resulting action-to-action logit. \textsc{ActionPost} denotes the remaining native operations of the action layer. Local Q/K modulation does not directly transform values or modify the mask or softmax operation.

\paragraph{Optional VLA routines.}
The binary flags $b_c$ and $b_f$ in Algorithm~\ref{alg:atrope-vla} distinguish observation-derived coefficient conditioning from prefix-derived query-token construction. We use the conventions $\textsc{ContextCoeff}(Z,m;0)=\varnothing$ and $\textsc{FutureQueries}(P_{1:H};0)=[\,]$. An empty context disables additional coefficient conditioning, whereas an empty query sequence leaves only the transported action tokens in the decoder suffix. Thus, $b_c=b_f=0$ selects the action-only token-transport path. When additional query tokens are present, the suffix is $[F;\hat h_{1:H}]$; $z_{\mathrm{act}}$ denotes only decoder outputs at action-token positions and excludes query-token outputs. The settings actually used in the reported VLA results are $b_c=1$ and $b_f=0$.

\paragraph{Visual cache and inference scope.}
Algorithm~\ref{alg:atrope-vla} prefills the observation prefix before action refinement and reuses its cache during suffix decoding. Algorithm~\ref{alg:atrope-wam} similarly constructs layer-specific visual K/V caches from the observation and context before the action-refinement loop. These cache inputs do not include the current noisy action chunk. The visual cache is therefore reused while action-dependent token transport and action-side Q/K corrections are recomputed during refinement. In the profiled Fast-WAM path, video-side Q/K computation is performed during cache construction once per query, whereas action-side Q/K computation is applied during each denoising step. Algorithm~\ref{alg:atrope-wam} specifies cached action inference rather than the complete joint video--action training graph. Both algorithms retain their native action-update procedures and return a normalized action chunk.

\subsection{Backbone-Specific Settings}
\label{app:backbone_settings}

\paragraph{Reported VLA configurations.}
All reported $\pi_{0.5}$ and StarVLA-$\pi$ configurations enable observation-derived coefficient conditioning ($b_c=1$) and disable prefix-derived query tokens ($b_f=0$), without benchmark-specific tuning of these AT-RoPE settings. Observation context from the native prefill conditions the operator coefficients together with the current candidate actions. Since $F=[\,]$, the decoder suffix contains exactly the native $H$ action positions:
\[
[F;\hat h_{1:H}]=[\hat h_1,\ldots,\hat h_H].
\]
Disabling additional query tokens does not disable ordered token transport.

\begin{table}[!htbp]
\centering
\begingroup

\caption{Fixed AT-RoPE settings for the reported VLA integrations. Generator sharing refers to sharing across feature blocks in addition to sharing across action positions. }
\label{tab:atrope_settings}

\small
\setlength{\tabcolsep}{5pt}
\renewcommand{\arraystretch}{1.15}

\begin{tabularx}{\linewidth}{@{}Xcc@{}}
\toprule
Setting & $\pi_{0.5}$ & StarVLA-$\pi$ \\
\midrule

Observation-derived coefficient conditioning, $b_c$
& \textbf{Enabled (1)} & \textbf{Enabled (1)} \\

Prefix-derived query tokens, $b_f$
& \textbf{Disabled (0)} & \textbf{Disabled (0)} \\

Additional query-token count
& 0 & 0 \\

Ordered token transport
& Enabled & Enabled \\

Transported feature channels
& 512 & 512 \\

Block width, $p$
& 4 & 4 \\

Number of generators, $K$
& 4 (shared) & 4 (shared) \\

Token-gate conditioning
& Token features; $s_h=1$ & Token features; $s_h=1$ \\

Local post-RoPE Q/K modulation
& Not used & Not used \\

\bottomrule
\end{tabularx}

\endgroup
\end{table}

Both VLA implementations use 512 transported channels, $p=4$, and four generators shared across blocks. Their gate in Eq.~(5) is
\[
\beta_i=\sigma\!\left(b_h(h_i)\right),
\]
with $s_h=1$ and the explicit action and refinement-time gate terms set to zero. Action conditioning remains in the operator coefficients, and native decoder time conditioning is retained. The $\pi_{0.5}$ checkpoint trained on the four LIBERO suites is reused for LIBERO, LIBERO-Pro, and LIBERO-Plus. Its RoboTwin and real-robot models retain the same added-component settings. StarVLA-$\pi$ uses the same VLA settings in its reported evaluations.

\paragraph{WAM integration and profiled Fast-WAM configuration.}
Both WAM integrations use token transport together with local Q/K modulation in the action and video branches, retaining their native joint video--action objective. The numerical settings audited for the profiled Fast-WAM configuration are listed in Table~\ref{tab:fastwam_settings}. The $b_c,b_f$ flags are specific to the optional VLA routines rather than switches for the WAM interface.

\begin{table}[!htbp]
\centering
\begingroup

\caption{Numerical settings of the profiled Fast-WAM configuration.
Width is the selected token width or the width per attention head.}
\label{tab:fastwam_settings}

\small
\setlength{\tabcolsep}{6pt}
\renewcommand{\arraystretch}{1.15}

\begin{tabularx}{\linewidth}{@{}Xrrrl@{}}
\toprule
Pathway & Width & $p$ & $K$ & Gate settings \\
\midrule

Token transport
& 512
& 4
& 4
& $b_h,b_a,b_\tau$; $s_{\max}=1$ \\

Action Q/K
& 128/head
& 4
& 8
& $g_a,g_\tau$; $\lambda_{\max}=1$ \\

Video Q/K
& 128/head
& 4
& 8
& $\lambda_{\max}=1$ \\

\bottomrule
\end{tabularx}

\endgroup
\end{table}

\subsection{Computational Cost and Measurement Protocol}
\label{app:computational_cost}

\begingroup

\paragraph{End-to-end profiling.}
AT-RoPE inference is profiled on one NVIDIA A100-SXM4-80GB with
batch size one, ten denoising steps, BF16 backbone computation,
and FP32 internal operator computation.
The native action-chunk lengths are $H=16$ for Fast-WAM and
$H=10$ for $\pi_{0.5}$.
For each profiled checkpoint, the observation input and initial
noise are fixed, execution is warmed up, and the median over ten
timed queries is reported.
Timings include the entire action query, not only one denoising step.

Table~\ref{tab:cost-overview} uses the latest Fast-WAM parallel-scan
measurement.
Its measured median is 216.33\,ms, displayed as 216\,ms.
The Fast-WAM baseline of 190\,ms is the original model's published
latency reference, while the $\pi_{0.5}$ baseline and AT-RoPE
latencies are measured values.
The backbone parameter denominators are the reported 6.02B and
3.35B sizes.

\begin{table}[!htbp]
\centering

\caption{
System-level computational costs.
Panel (a) reports complete ten-step queries and additional parameters;
panel (b) reports the measured Fast-WAM training comparison.
Parameter fractions use the rounded backbone sizes.
}
\label{tab:cost-overview}

\small
\setlength{\tabcolsep}{4.5pt}
\renewcommand{\arraystretch}{1.15}

\textbf{(a) Parameters and inference latency}
\par\vspace{4pt}

\begin{tabularx}{\linewidth}{@{}Xcrrr@{}}
\toprule

Backbone
    & Backbone params.
    & AT-RoPE addition
    & Base $\rightarrow$ Ours (ms)
    & Diff. (ms) \\

\midrule

Fast-WAM
    & 6.02B
    & 47,378 ($\approx0.00079\%$)
    & $190\rightarrow216$
    & \textbf{26} \\

$\pi_{0.5}$
    & 3.35B
    & 11,375 ($\approx0.00034\%$)
    & $66.5\rightarrow69.9$
    & \textbf{3.4} \\

\bottomrule
\end{tabularx}

\par\vspace{8pt}
\textbf{(b) Fast-WAM training time and peak reserved memory}
\par\vspace{4pt}

\begin{tabularx}{\linewidth}{@{}Xrrr@{}}
\toprule

Metric
    & Baseline
    & AT-RoPE
    & Increase \\

\midrule

Training wall-clock time
    & 8\,h\,45\,min
    & 9\,h\,18\,min
    & \textbf{33\,min} \\

Peak reserved GPU memory per device
    & 75.87\,GiB
    & 77.67\,GiB
    & \textbf{1.80\,GiB} \\

\bottomrule
\end{tabularx}
\end{table}

The added modules contain fewer than $0.001\%$ of the backbone
parameters in both profiled models and introduce no additional
attention or feed-forward layers.
In the recorded LIBERO execution schedule, Fast-WAM executes ten
control steps at 20\,Hz between replanning calls, corresponding
to a 500\,ms execution interval; its rounded 216\,ms query latency
is 43.2\% of that interval.
The $\pi_{0.5}$ schedule executes five steps, giving a 250\,ms
interval and a query-latency ratio of approximately 28\%.
These ratios compare model inference with the executed-action interval.

\paragraph{Training time and memory.}
The recorded Fast-WAM training runs use the same optimizer, learning-rate schedule, and update count. AT-RoPE adds 33 minutes of wall-clock time and 1.80\,GiB of peak \emph{reserved} GPU memory per device. Reserved memory is reported using the supplied measurement convention, rather than relabelled as allocated tensor memory. Training time and peak-memory values for the other backbones are not part of this cost record.

\paragraph{Isolated component measurements.}
Table~\ref{tab:component-costs} separates the additional parameters and standalone execution times of token transport and local Q/K modulation. The common microbenchmark settings are $H=16$, $p=4$, and batch size one on the same GPU and precision configuration. Modules are instantiated separately; each configuration is run in a fresh process after 50 warm-up iterations, followed by three rounds of 200 timed iterations, with median latency reported. These standalone eager/JIT timings have different execution boundaries from the integrated compiled query and are not an additive decomposition of Table~\ref{tab:cost-overview}.

\begin{table}[!htbp]

\centering
\caption{Additional parameters and isolated component latency at matched $H=16$, $p=4$, and batch size one. Q/K values include shared preparation amortized over 30 layers; parameter counts are totals for each branch.}
\label{tab:component-costs}
\small
\setlength{\tabcolsep}{7pt}
\renewcommand{\arraystretch}{1.15}
\begin{tabularx}{\linewidth}{@{}Xrr@{}}
\toprule
Component & Added parameters & Isolated latency \\
\midrule
Fast-WAM token transport & 4,215 & 3.105\,ms/call \\
Fast-WAM action Q/K & 5,236 & 0.504\,ms/layer \\
Fast-WAM video Q/K & 37,927 & 0.530\,ms/layer \\
$\pi_{0.5}$ token transport & 11,375 & 0.548\,ms/call \\
\bottomrule
\end{tabularx}
\end{table}

Fast-WAM's action Q/K preparation and 30-layer application take 15.132\,ms in the standalone measurement, giving 0.5044\,ms/layer after amortization. Video Q/K takes 15.900\,ms per query in the corresponding standalone measurement, or 0.5300\,ms/layer. Action Q/K is invoked at each denoising step, while video Q/K is computed once per query and reused. The matched-length $\pi_{0.5}$ microbenchmark constructs an $H=16$ input from recorded inputs; its native $H=10$ isolated token-transport call takes 0.514\,ms. The Fast-WAM token microbenchmark uses the sequential standalone module, whereas the 216\,ms integrated inference path uses parallel prefix evaluation.

\paragraph{Trace-attributed operator costs.}
For $\pi_{0.5}$, identifiable matrix-exponential GPU kernels total 1.269\,ms/query, equivalent to 1.82\% of its 69.9\,ms query latency. Other kernels labelled midpoint/prefix total 0.088\,ms, or 0.13\%. These are identifiable trace categories; compiler-fused operations remain grouped. The compiled Fast-WAM trace does not resolve an equally reliable separate percentage for these categories. Its prefix implementation is assessed through the isolated scan measurements and the full-query comparison below. 

\par
\endgroup

\subsection{Prefix-Scan Implementation and Scaling}
\label{app:scan_scaling}

\begingroup

\paragraph{Sequential and parallel implementations.}
The defining recurrence is $P_i=P_{i-1}U_i$. Matrix multiplication is associative, so the products can be reassociated while preserving the order $U_1,\ldots,U_i$. Fast-WAM's reported optimized inference path uses a Hillis--Steele parallel scan; $\pi_{0.5}$'s reported path uses \texttt{jax.lax.scan}. A separately benchmarked $\pi_{0.5}$ variant uses \texttt{jax.lax.associative\_scan}. Local Q/K modulation does not require a second prefix scan.

\begin{table}[!htbp]

\centering
\caption{Isolated prefix-product timings. Panel (a) compares implementations at $H=16$, $p=4$, and batch size one. Panel (b) varies Fast-WAM chunk length using the CUDA Graph microbenchmark at $p=4$, $B=1$; times in panel (b) are rounded to whole microseconds.}
\label{tab:scan-costs}
\small
\setlength{\tabcolsep}{6pt}
\renewcommand{\arraystretch}{1.15}
\textbf{(a) Sequential versus parallel implementations}\par\vspace{4pt}
\begin{tabularx}{\linewidth}{@{}Xrrr@{}}
\toprule
Implementation / mode & Sequential ($\mu$s) & Parallel ($\mu$s) & Speedup \\
\midrule
Fast-WAM / CUDA Graph & 91.14 & \textbf{40.96} & $2.23\times$ \\
Fast-WAM / eager & 989.18 & \textbf{424.96} & $2.33\times$ \\
$\pi_{0.5}$ / JAX & 315.55 & \textbf{108.86} & $2.90\times$ \\
\bottomrule
\end{tabularx}
\par\vspace{8pt}
\textbf{(b) Fast-WAM scan latency versus chunk length}\par\vspace{4pt}
\begin{tabularx}{\linewidth}{@{}l*{4}{>{\centering\arraybackslash}X}@{}}
\toprule
Chunk length $H$ & 16 & 32 & 64 & 128 \\
\midrule
Sequential ($\mu$s) & 91 & 177 & 300 & 549 \\
\textbf{Parallel ($\mu$s)} & \textbf{41} & \textbf{41} & \textbf{47} & \textbf{54} \\
\bottomrule
\end{tabularx}
\end{table}

\paragraph{Measured acceleration and numerical agreement.}
In the fixed-input Fast-WAM profiling comparison, replacing the sequential scan reduces complete-query median latency from 223.54 to 216.33\,ms, saving 7.21\,ms. The latter is the optimized path reported in Table~\ref{tab:cost-overview}. Parallel scans outperform their sequential counterparts throughout the tested $H\in\{8,16,32,64,128,256\}$ grid. Across the numerical tests with $H$ from 8 to 256, $p\in\{4,8\}$, and batch sizes 1 and 16, the maximum absolute deviation from an FP64 sequential reference is approximately $6.9\times10^{-6}$. The parallel scan preserves mathematical operator order with a different floating-point parenthesization.

\paragraph{Action-chunk length.}
Increasing $H$ eightfold from 16 to 128 raises Fast-WAM parallel-prefix latency from 41 to 54\,$\mu$s, compared with 91 to 549\,$\mu$s sequentially. At $H=128$, the parallel scan is approximately ten times faster. Associative scanning reduces prefix dependency depth from $O(H)$ to $O(\log H)$; this statement concerns parallel depth rather than total model runtime. In separate sequential token-module measurements at $p=4$, increasing $H$ from 8 to 128 raises Fast-WAM latency from 2.66 to 9.35\,ms and $\pi_{0.5}$ latency from 0.47 to 1.74\,ms. These are increases of 3.52 and 3.70 times for a sixteenfold increase in action length.

\paragraph{Block width.}
Across $p\in\{2,4,8,16\}$, Fast-WAM's isolated token-module latency varies by less than 1.2\%; its action and video Q/K timings are approximately flat, and $\pi_{0.5}$ shows small, non-monotonic variation. The $p=4$ microbenchmark uses trained weights and recorded denoising inputs; other block widths use synthetic generators with matrix norms calibrated to the $p=4$ distribution. Larger individual blocks reduce the number of blocks, while generator sharing and GPU execution overhead also affect runtime. The measurements characterize the tested implementation and range, rather than asserting block-width-independent arithmetic complexity.

\par
\endgroup

\section{Additional Experiments}
\label{app:experiments}

We supplement the main evaluations with related-encoding comparisons, controlled prefix-processing alternatives, repeated-run statistics, recovery from intermediate candidate corruption, sensitivity to demonstration variation, and zero-shot robustness on LIBERO-Plus. These experiments examine different aspects of the method: the encoding/transport design, its stability, and its behavior when action candidates or demonstrations vary.

\subsection{Related Encodings and Controlled Comparisons}
\label{app:encoding_comparisons}

\begingroup

\paragraph{Relation to existing formulations.}
CoPE studies contextual positional structure, and CARoPE accumulates content-dependent rotary phases for query/key encoding. LieRE learns positional rotations through skew-symmetric generators, while Path Development Networks use ordered products of matrix exponentials for path-based sequence modeling. AT-RoPE addresses their role inside joint action refinement: current candidate actions parameterize feature operators, preceding operators are composed in candidate execution order, and the resulting transforms update the representations of the actions being revised. The prefix is recomputed as the candidate chunk evolves, while the native positional structure and joint decoding remain intact.

\paragraph{Adaptation protocol.}
We implement and train CoPE, CARoPE, LieRE, and SoPE adaptations within Fast-WAM using the same backbone, training data, data-processing pipeline, optimizer, learning-rate schedule, and number of training updates as AT-RoPE. SoPE provides a complementary geometry-aware rotary encoding: its spherical-coordinate formulation models spatial positions and directional angles. It tests whether a spatially structured positional adaptation reproduces the benefit of conditioning feature transport on candidate-action content and execution order.

\begin{table}[!htbp]

\centering
\caption{Encoding adaptations within Fast-WAM on LIBERO under the same data and training configuration. Success rates are percentages; $\Delta$ Avg. is the difference from AT-RoPE in percentage points (variant minus ours). Native and AT-RoPE rows reproduce the main-paper reference results.}
\label{tab:encoding-controls}
\small
\setlength{\tabcolsep}{4pt}
\renewcommand{\arraystretch}{1.15}
\begin{tabularx}{\linewidth}{@{}Xrrrrrr@{}}
\toprule
Configuration & Spatial & Object & Goal & Long & Avg. & $\Delta$ Avg. \\
\midrule
Fast-WAM & \textbf{98.2} & \textbf{100.0} & 97.0 & 95.2 & 97.60 & $-1.00$ \\
+CoPE & 83.6 & 95.6 & 90.6 & 61.6 & 82.85 & $-15.75$ \\
+CARoPE & 72.4 & 89.8 & 80.6 & 58.8 & 75.40 & $-23.20$ \\
+LieRE & 84.8 & 97.0 & 88.4 & 64.6 & 83.70 & $-14.90$ \\
+SoPE & 88.6 & 98.2 & 91.0 & 78.8 & 89.15 & $-9.45$ \\
\midrule
\textbf{+AT-RoPE} & \textbf{98.2} & \textbf{100.0} & \textbf{99.0} & \textbf{97.2} & \textbf{98.60} & --- \\
\bottomrule
\end{tabularx}
\end{table}

AT-RoPE exceeds all four adaptations on every suite, with average margins of 15.75, 23.20, 14.90, and 9.45 points over CoPE, CARoPE, LieRE, and SoPE, respectively. The corresponding LIBERO-Long margins are 35.6, 38.4, 32.6, and 18.4 points. Relative to the native Fast-WAM encoding, AT-RoPE improves average success by 1.0 point and Long success by 2.0 points. The comparisons assess these adaptations in the specified action-generation setting; the structural controls below examine the contribution of the transport interface and composition rule.

\subsection{Prefix-Processing and Interface Controls}
\label{app:prefix_controls}

We evaluate additional token-side variants on Fast-WAM under the same RoboTwin~2.0 Clean2Random training and evaluation setup. All prefix-processing variants retain the same local Q/K modulation architecture and are trained separately with their respective token-side designs.

\paragraph{Variant definitions.}
\emph{Local} uses $P_{i-1}=I$; \emph{Sum-prefix} uses $P_{i-1}=\exp(\sum_{k<i}A_k)$; and \emph{Ordered-prefix} uses $P_{i-1}=U_1\cdots U_{i-1}$, with $U_i=\exp(A_i)$. Each uses the centered factor $M_i=P_{i-1}\exp(A_i/2)$ and the same gated token-update form.
\emph{Prefix-GRU + learned readout} summarizes preceding candidate actions through a recurrent state and injects this context into the current token. \emph{Shared-prefix learned readout} retains AT-RoPE's operator construction and ordered-prefix rule but replaces direct operator application with a learned readout of the current token and prefix representation. It therefore tests the transport interface while retaining the prefix construction.

\emph{Reverse-prefix transport} replaces the forward prefix with
\[
P_{i-1}^{\mathrm{rev}}=U_{i-1}\cdots U_2U_1,
\]
while retaining the same preceding-action positions, current-action half-step factor, gated update, supervision, and actual execution order. This variant changes operator multiplication direction, not the order in which the robot executes actions.

\begin{table}[!htbp]

\centering
\caption{Controlled prefix-processing comparisons on Fast-WAM / RoboTwin~2.0. Success rates (\%); parenthesized values are differences from the full AT-RoPE configuration in percentage points. Local and Sum-prefix reproduce the main-paper ablations.}
\label{tab:prefix-controls}
\small
\setlength{\tabcolsep}{7pt}
\renewcommand{\arraystretch}{1.15}
\begin{tabularx}{\linewidth}{@{}Xrr@{}}
\toprule
Token-side variant & Clean & Randomized \\
\midrule
Local & $78.7\;(-1.4)$ & $2.3\;(-1.0)$ \\
Sum-prefix & $79.1\;(-1.0)$ & $2.7\;(-0.6)$ \\
Prefix-GRU + learned readout & $78.7\;(-1.4)$ & $2.8\;(-0.5)$ \\
Shared-prefix learned readout & $79.5\;(-0.6)$ & $3.1\;(-0.2)$ \\
Reverse-prefix transport & $79.6\;(-0.5)$ & $2.9\;(-0.4)$ \\
\midrule
\textbf{AT-RoPE: forward-prefix transport} & \textbf{80.1} & \textbf{3.3} \\
\bottomrule
\end{tabularx}
\end{table}

\paragraph{Interface and composition effects.}
AT-RoPE improves over the shared-prefix learned readout by 0.6/0.2 points in Clean/Randomized success, supporting direct operator transport over the tested readout interface. It improves over reverse-prefix transport by 0.5/0.4 points, supporting the specified forward composition. The reverse variant remains stronger than Local in both conditions, consistent with its retention of ordered prefix information. The comparison with Prefix-GRU adds a recurrent prefix-processing alternative rather than only removing preceding-action information.

\paragraph{Complementary pathways.}
The main-paper token/QK ablation reports average success of 39.9\% without either addition, 41.0\% with token transport only, 40.5\% with Q/K modulation only, and 41.7\% with both. Their combination improves over the individual pathways by 0.7 and 1.2 points, respectively. The separate five-training-run prefix study reports averages of 40.53\%, 40.87\%, and 41.66\% for Local, Sum-prefix, and ordered transport. These results complement the additional interface controls in Table~\ref{tab:prefix-controls}.

\par
\endgroup

\subsection{Repeated-Run Main-Benchmark Results}
\label{app:run_variability}

\begingroup

We report five runs for each of the four AT-RoPE-equipped backbones on LIBERO and RoboTwin~2.0. For run $r$, the benchmark score $S_r$ is computed before aggregating over runs: it is the mean of the four LIBERO suites, or the mean of RoboTwin Clean and Randomized success. For $n=5$, we calculate
\begin{equation}
\bar S=\frac1n\sum_{r=1}^{n}S_r,
\qquad
s_S=\sqrt{\frac{1}{n-1}\sum_{r=1}^{n}(S_r-\bar S)^2},
\qquad
\mathrm{CI}_{95\%}=\bar S\pm t_{0.975,4}\frac{s_S}{\sqrt5},
\label{eq:appendix-run-ci}
\end{equation}
where $t_{0.975,4}\approx2.776$. Standard deviations are computed from the five run-level averages, not by averaging component standard deviations. Confidence intervals describe the mean across runs. Baseline entries are the original manuscript's point estimates, rather than a separate set of baseline retraining runs. Interval endpoints are displayed to one decimal place, with calculations performed before rounding.

\begin{table}[!htbp]

\centering
\caption{Main-benchmark results across five runs of each AT-RoPE configuration. Scores are percentages; gain is in percentage points relative to the reported baseline reference.}
\label{tab:main-run-variability}
\small
\setlength{\tabcolsep}{4.3pt}
\renewcommand{\arraystretch}{1.20}
\begin{tabular*}{\linewidth}{@{\extracolsep{\fill}}llrrrr@{}}
\toprule
\multirow{2}{*}{\textbf{Benchmark}} & \multirow{2}{*}{\textbf{Backbone}} & \multirow{2}{*}{\shortstack[r]{\textbf{Baseline}\\\textbf{reference}}} & \multicolumn{3}{c}{\textbf{AT-RoPE}} \\
\cmidrule(l){4-6}
& & & Mean $\pm$ SD & Gain (pp) & 95\% CI \\
\midrule
\multirow{4}{*}{\textbf{LIBERO}}
& $\pi_{0.5}$ & 96.9 & \textbf{97.51} $\pm$ 0.11 & \textbf{+0.61} & $[97.4,\;97.7]$ \\
& StarVLA-$\pi$ & 95.4 & \textbf{97.37} $\pm$ 0.16 & \textbf{+1.97} & $[97.2,\;97.6]$ \\
& Fast-WAM & 97.6 & \textbf{98.65} $\pm$ 0.15 & \textbf{+1.05} & $[98.5,\;98.8]$ \\
& OpenWAM-$\alpha$ & 99.3 & \textbf{99.37} $\pm$ 0.06 & \textbf{+0.07} & $[99.3,\;99.4]$ \\
\addlinespace[4pt]
\midrule
\addlinespace[4pt]
\multirow{4}{*}{\textbf{RoboTwin 2.0}}
& StarVLA & 24.9 & \textbf{25.82} $\pm$ 0.17 & \textbf{+0.92} & $[25.6,\;26.0]$ \\
& $\pi_{0.5}$ & 58.4 & \textbf{59.34} $\pm$ 0.15 & \textbf{+0.94} & $[59.2,\;59.5]$ \\
& Fast-WAM & 39.9 & \textbf{41.79} $\pm$ 0.22 & \textbf{+1.89} & $[41.5,\;42.1]$ \\
& OpenWAM-$\alpha$ & 69.0 & \textbf{69.94} $\pm$ 0.30 & \textbf{+0.94} & $[69.6,\;70.3]$ \\
\bottomrule
\end{tabular*}
\end{table}

Across the 40 run-level benchmark scores, 39 exceed the corresponding reported baseline reference and one matches it. Overall-score sample standard deviations range from approximately 0.06 to 0.30 points. For $\pi_{0.5}$ on LIBERO, all five averages lie between 97.40\% and 97.70\%, compared with the 96.9\% baseline reference. OpenWAM-$\alpha$ maintains near-ceiling performance of $99.37\pm0.06\%$, with a small observed mean gain over 99.3\%. The suite-specific and condition-specific results in Table~\ref{tab:main-run-variability} give a more detailed view of this stability.

Every reported AT-RoPE run exceeds its backbone's main-paper baseline on LIBERO-Long. The five-run Long means improve over those references by 2.16, 5.36, 2.00, and 0.44 points for $\pi_{0.5}$, StarVLA-$\pi$, Fast-WAM, and OpenWAM-$\alpha$, respectively. On RoboTwin~2.0, all five runs of every backbone exceed the corresponding reference in both Clean and Randomized conditions. These comparisons describe reproducibility relative to reported reference scores; the confidence intervals in Table~\ref{tab:main-run-variability} quantify AT-RoPE run-level means.

\par
\endgroup

\subsection{Correction of Corrupted Candidate Prefixes}
\label{app:prefix_recovery}

\begingroup

\paragraph{Controlled intervention.}
We evaluate Fast-WAM with and without AT-RoPE on RoboTwin, using 900 cases per model. At the fifth step of a ten-step denoising schedule, Gaussian perturbations are injected once into the first 25\% of the action chunk. The affected actions enter the prefixes used by later tokens. Perturbations affect non-gripper dimensions, with magnitude set to one per-dimension action scale. Within each model, perturbed and unperturbed runs share the same initial noise; the baseline and AT-RoPE receive matched perturbations in physical action units. The remaining denoising steps then proceed normally and jointly refine the entire action chunk.

\paragraph{Metrics.}
Let $P$ denote the perturbed prefix, $X$ the action segment selected for execution, and $\delta_{\mathrm{eff}}$ the perturbation applied to the intermediate iterate. The final predictions with and without intervention are $a_{\mathrm{pert}}$ and $a_{\mathrm{clean}}$. We measure
\begin{equation}
\begin{aligned}
R&=1-\frac{\operatorname{RMS}_{P}(a_{\mathrm{pert}}-a_{\mathrm{clean}})}{\operatorname{RMS}_{P}(\delta_{\mathrm{eff}})},\\[3pt]
\Delta\mathrm{MSE}_{X}
&=\mathrm{MSE}_{X}(a_{\mathrm{pert}},a_{\mathrm{demo}})
-\mathrm{MSE}_{X}(a_{\mathrm{clean}},a_{\mathrm{demo}}).
\end{aligned}
\label{eq:appendix-prefix-recovery}
\end{equation}
Thus, $R=1$ means that the injected deviation has been completely removed relative to the unperturbed prediction. $R$ is a normalized recovery measure, not an episode success rate. The second metric measures the change in demonstration-referenced error over the segment selected for execution.

\begin{table}[!htbp]

\centering
\caption{Recovery from intermediate prefix corruption on RoboTwin using Fast-WAM, with 900 cases per model. Paired effects are AT-RoPE minus baseline; CI denotes the reported paired 95\% confidence interval.}
\label{tab:prefix-recovery}
\small
\setlength{\tabcolsep}{7pt}
\renewcommand{\arraystretch}{1.16}
\begin{tabularx}{\linewidth}{@{}Xrr@{}}
\toprule
\textbf{Prefix recovery (\%)} & \textbf{Baseline} & \textbf{AT-RoPE} \\
\midrule
Normalized recovery, $100R$ & 99.630 & \textbf{99.642} \\
\addlinespace[7pt]
\textbf{Paired effect} & \textbf{Estimate} & \textbf{95\% CI} \\
\cmidrule(lr){1-1}\cmidrule(lr){2-2}\cmidrule(l){3-3}
Recovery difference $\Delta R$ ($\times10^{-4}$) & $+1.12$ & $[+0.47,\;+1.84]$ \\
Difference in $\Delta\mathrm{MSE}_{X}$ ($\times10^{-6}$) & $+2.00$ & $[-6.20,\;+10.00]$ \\
\bottomrule
\end{tabularx}
\end{table}

\paragraph{Results.}
AT-RoPE attains 99.642\% normalized prefix recovery. The paired recovery estimate is positive, with its interval entirely above zero, indicating a small improvement over the baseline in this diagnostic. The paired difference in perturbation-induced execution-segment error is close to zero and its interval spans zero. These results support effective revision of corrupted intermediate candidates despite the added prefix dependency. They are consistent with recomputing the prefix from the updated candidates at each refinement step rather than retaining an earlier prefix as a fixed commitment.

This intervention isolates intermediate candidate corruption. Complete task execution is assessed separately by the benchmark results and the real-robot evaluations; a Gaussian denoising intervention is not a simulation of every physical execution failure.

\par
\endgroup

\subsection{Sensitivity to Incidental Demonstration Variation}
\label{app:demonstration_variation}

\begingroup

A separate training-data diagnostic compares Fast-WAM with and without AT-RoPE under two conditions: reference demonstrations and demonstrations containing task-irrelevant movement variation. Each of the four model--training-condition combinations is evaluated over 500 trials. Unlike the intervention in Section~\ref{app:prefix_recovery}, this diagnostic changes the demonstrations used for training rather than injecting noise into a candidate action during inference.

\begin{table}[!htbp]

\centering
\caption{Task success under reference and varied-demonstration training. Counts are successful trials/total trials. Changes and advantages are in percentage points.}
\label{tab:demonstration-variation}
\small
\setlength{\tabcolsep}{6pt}
\renewcommand{\arraystretch}{1.18}
\begin{tabularx}{\linewidth}{@{}Xrrr@{}}
\toprule
Policy & \shortstack[r]{Reference\\demonstrations} & \shortstack[r]{Varied\\demonstrations} & Change \\
\midrule
Fast-WAM baseline & 78.8\% (394/500) & 77.4\% (387/500) & $-1.4$ \\
\textbf{Fast-WAM + AT-RoPE} & \textbf{81.0\%} (405/500) & \textbf{80.2\%} (401/500) & $-0.8$ \\
\midrule
\textbf{AT-RoPE advantage} & $+2.2$ & $+2.8$ & $+0.6$ \\
\bottomrule
\end{tabularx}
\end{table}

AT-RoPE retains its success-rate advantage in both conditions. Introducing the demonstration variation reduces baseline success by 1.4 points and AT-RoPE success by 0.8 points. Let $S_{m,0}$ and $S_{m,v}$ denote percentage success rates under reference and varied-demonstration training. The observed difference between their changes is
\begin{equation}
I=(S_{\mathrm{AT},v}-S_{\mathrm{AT},0})-(S_{\mathrm{base},v}-S_{\mathrm{base},0})
=(-0.8)-(-1.4)=+0.6\}.
\label{eq:appendix-demonstration-interaction}
\end{equation}
The relative advantage increases from 2.2 to 2.8 points. Under this tested variation, the additional prefix pathway remains beneficial and does not exhibit a larger observed performance decrease. These are descriptive effects from the reported counts; they are distinct from the paired candidate-recovery diagnostic above.

\par
\endgroup

\subsection{Zero-Shot Robustness on LIBERO-Plus}
\label{app:libero_plus_details}

We further evaluate AT-RoPE on LIBERO-Plus to assess zero-shot robustness under distribution shifts in camera viewpoint, robot configuration, language, lighting, background, observation noise, and scene layout. Table~\ref{tab:libero_plus} reports both VLA and WAM methods. For $\pi_{0.5}$, the LIBERO, LIBERO-Pro, and LIBERO-Plus evaluations reuse the checkpoint described in Section~\ref{app:backbone_settings}.

AT-RoPE increases the aggregate score from 85.2\% to 85.5\% for $\pi_{0.5}$, a gain of 0.3 percentage points, and from 51.5\% to 72.2\% for Fast-WAM, a gain of 20.7 percentage points. Fast-WAM improves in all seven displayed perturbation categories, including camera viewpoint ($+38.2$ points), observation noise ($+40.3$), and language ($+17.2$). The $\pi_{0.5}$ gains occur in robot configuration, language, lighting, background, and layout, while camera and noise success decrease. The remaining aggregate and category-specific values are retained as reported.

\begin{table*}[!htbp]
\centering
\caption{\textbf{Zero-shot robustness on LIBERO-Plus.} Success rates (\%). Bold and underline denote the best and second-best displayed values within each paradigm. Avg. reproduces the reported aggregate score.}
\label{tab:libero_plus}
\begingroup
\small
\setlength{\tabcolsep}{4.0pt}
\renewcommand{\arraystretch}{1.10}
\begin{tabular*}{\textwidth}{@{\extracolsep{\fill}}lrrrrrrrr@{}}
\toprule
\textbf{Method} & \textbf{Camera} & \textbf{Robot} & \textbf{Lang.} & \textbf{Light} & \textbf{BG} & \textbf{Noise} & \textbf{Layout} & \textbf{Avg.} \\
\midrule
\multicolumn{9}{c}{\textbf{VLA}} \\
\midrule
$\pi_0$ & 13.8 & 6.0 & 58.8 & 85.0 & 81.4 & 79.0 & 68.9 & 53.6 \\
OpenVLA-OFT & 56.4 & 31.9 & 79.5 & 88.7 & 93.3 & 75.8 & 74.2 & 69.6 \\
StarVLA & 52.5 & 49.8 & \textbf{88.5} & 95.7 & 95.7 & 73.0 & 76.9 & 74.1 \\
ABot-M0 & 60.4 & 67.9 & 86.4 & 96.2 & 91.6 & 86.4 & 82.6 & 80.5 \\
$\pi_{0.5}$ & \textbf{78.4} & 73.6 & 80.8 & 96.2 & 94.1 & \textbf{89.0} & 84.5 & 85.2 \\
ACoT-VLA & \underline{72.6} & \textbf{82.6} & \underline{87.5} & \textbf{97.7} & \underline{96.5} & 87.8 & \textbf{88.1} & \textbf{86.6} \\
$\pi_{0.5}$ (AT-RoPE) & 69.9 & \underline{73.8} & 84.4 & \underline{97.0} & \textbf{98.6} & \underline{88.1} & \underline{86.4} & \underline{85.5} \\
\midrule
\multicolumn{9}{c}{\textbf{WAM}} \\
\midrule
Being-H0.7 & \textbf{82.0} & 59.0 & 82.8 & \underline{97.8} & \textbf{90.0} & \underline{93.5} & \textbf{88.5} & 82.1 \\
Cosmos-Policy & 75.8 & 63.3 & 81.7 & 96.5 & 88.9 & 92.7 & 82.2 & 82.2 \\
ImageWAM & \underline{80.8} & 50.3 & \textbf{91.4} & \textbf{98.1} & 85.5 & \textbf{93.8} & 80.5 & \underline{83.1} \\
ABot-M0.5 & 70.5 & \textbf{87.4} & \underline{88.6} & 94.0 & \underline{89.7} & 75.5 & \underline{85.2} & \textbf{83.4} \\
OpenWAM-$\alpha$ & 33.8 & \underline{76.1} & 88.0 & 97.0 & 87.1 & 39.8 & 77.5 & 69.2 \\
Fast-WAM & 16.4 & 44.5 & 68.9 & 78.2 & 53.7 & 37.7 & 60.7 & 51.5 \\
Fast-WAM (AT-RoPE) & 54.6 & 61.7 & 86.1 & 91.3 & 55.7 & 78.0 & 78.8 & 72.2 \\
\bottomrule
\end{tabular*}
\endgroup
\end{table*}

\section{Real-World Experimental Details}
\label{app:real_world}

\subsection{Robot and Camera Configurations}
\label{app:real_world_hardware}

We use two robot configurations. All cameras in both configurations are Intel RealSense D435 units.

\paragraph{Franka Research 3 with XHand.}
The first configuration combines a Franka Research~3 (FR3) arm with an XHand dexterous hand.
Its observation setup comprises two third-person cameras and one wrist-mounted camera.

\paragraph{AgileX PiPER.}
The second configuration uses an AgileX PiPER arm.
Its observation setup comprises one third-person camera and one wrist-mounted camera.

\begin{figure}[!t]
    \centering
    \includegraphics[width=\linewidth]{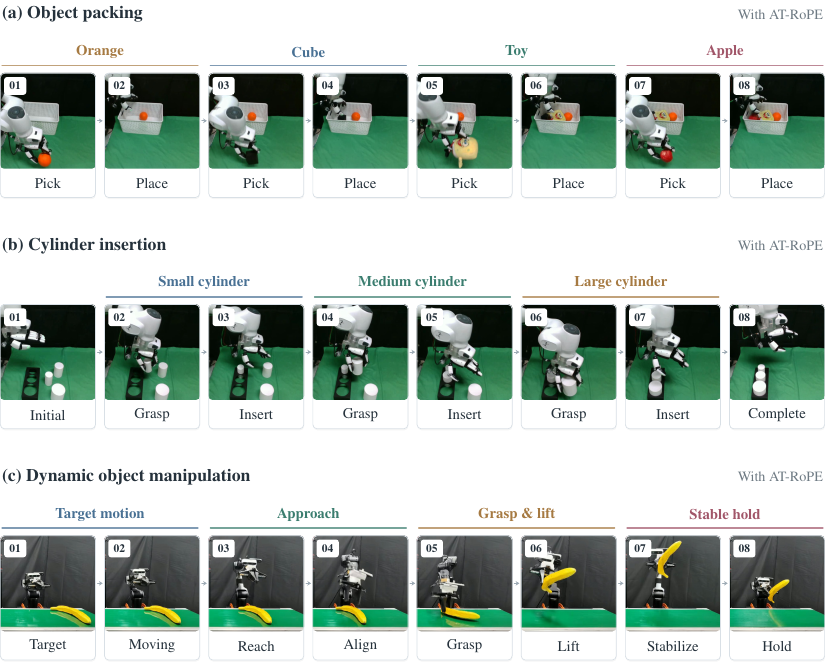}
    \caption{\textbf{Selected real-world executions with AT-RoPE.}
    (a) \emph{Object packing}: one policy sequentially picks and places four objects into the same basket.
    (b) \emph{Cylinder insertion}: three differently sized cylinders are aligned with and inserted into their matching holes.
    (c) \emph{Dynamic object manipulation}: the robot approaches, grasps, lifts, and holds a target moving on a conveyor belt.
    Frames progress from left to right within each row, with a fixed spatial crop for each task. Numbers denote frame order; intervals between selected frames vary.}
    \label{fig:real_world_task_sequences}
\end{figure}

\subsection{Task Descriptions}
\label{app:real_world_tasks}

\paragraph{Object packing.}
A single policy sequentially transfers an orange, a cube, a toy, and an apple into the same basket.
The objective is to place all four objects inside.
Figure~\ref{fig:real_world_task_sequences}(a) combines the object-specific recordings in execution order: each pair shows pickup and placement, with the accumulated basket contents retained across successive transfers.

\paragraph{Cylinder insertion.}
The robot inserts three differently sized cylinders into corresponding holes.
Figure~\ref{fig:real_world_task_sequences}(b) shows the robot handling the small, medium, and large cylinders in order, transporting each to its matching opening before lowering and releasing it.
This couples size matching with alignment during insertion.

\paragraph{Dynamic object manipulation.}
The robot grasps and lifts a banana moving on a conveyor belt.
Figure~\ref{fig:real_world_task_sequences}(c) shows the target approaching from the right, gripper approach and closure, and lifting followed by stable holding.
The changing target position requires the approach and grasp timing to be coordinated throughout acquisition.

\subsection{Matched Cylinder-Insertion Analysis}
\label{app:cylinder_matched}

We complement the task-success evaluation in Section~\ref{sec:real_world} with a separate matched recording study of $\pi_{0.5}$ and $\pi_{0.5}$ + AT-RoPE on the Franka--XHand platform.
This study links measured motion fluctuations to the execution behavior of a precision-sensitive manipulation task.

\paragraph{Controlled acquisition and timestamp alignment.}
Initial cylinder arrangements are matched between methods; the robot, hand, objects, and cameras are shared.
Logged execution settings are fixed: a 20-Hz control rate, action horizon of 30, execution of 16 steps per prediction, and action-smoothing coefficient of 0.5.
We record actual arm and hand feedback, issued joint targets, and external and wrist-camera videos.
The analysis uses the measured end-effector transform in the robot base frame.
Each video frame carries a host-receipt timestamp, and each robot-state measurement is timestamped at its read midpoint.
Nearest-time matching on this shared host clock gives an approximately 24-ms per-recording 95th-percentile absolute frame-to-arm offset.

\paragraph{Common processing and motion metrics.}
Measured Cartesian positions are linearly interpolated onto a common 20-Hz time grid.
Forward differences with $\Delta t=0.05$\,s give signed XYZ velocities; no additional low-pass smoothing is applied before spectral analysis.
Let $c_{a,k}$ be the orthonormal DCT-II coefficient of velocity axis $a\in\{x,y,z\}$, with $N$ velocity samples.
We aggregate energy across axes as $E_k=\sum_a c_{a,k}^2$, with frequency $f_k=20k/(2N)$, and compute
\begin{equation}
    \mathrm{RMS}_{\mathrm{HF}}
    =\sqrt{\frac{1}{N}\sum_{k:f_k>2\,\mathrm{Hz}} E_k},
    \qquad
    \rho_{\mathrm{HF}}
    =100\,\frac{\sum_{k:f_k>2\,\mathrm{Hz}} E_k}
                   {\sum_{k=1}^{N-1}E_k}.
    \label{eq:real_world_hf}
\end{equation}
where $\mathrm{RMS}_{\mathrm{HF}}$ measures absolute high-frequency velocity fluctuations in mm/s, and $\rho_{\mathrm{HF}}$ measures their fraction of non-DC velocity energy in percent.
The 2-Hz cutoff defines the evaluated frequency band.
Each execution contributes one value, and group summaries use equal execution weights and sample standard deviations.
Paired differences use matched initial arrangements as the statistical unit.

\paragraph{Execution windows and outcomes.}
Full-execution analysis starts at the first issued command and ends at the last command/state common endpoint, retaining pauses, failed attempts, and recovery motions.
An additional initial 20-s window gives every execution the same observation duration, controlling for differences in stopping time and prolonged holding.
It matches elapsed duration rather than imposing stage alignment.
Success requires all three cylinders to be placed in their corresponding holes.
Recording stops are operator-triggered except for a baseline execution that reaches the 4,000-action-step limit.

\begin{figure}[!ht]
    \centering
   
    \includegraphics[width=\linewidth]{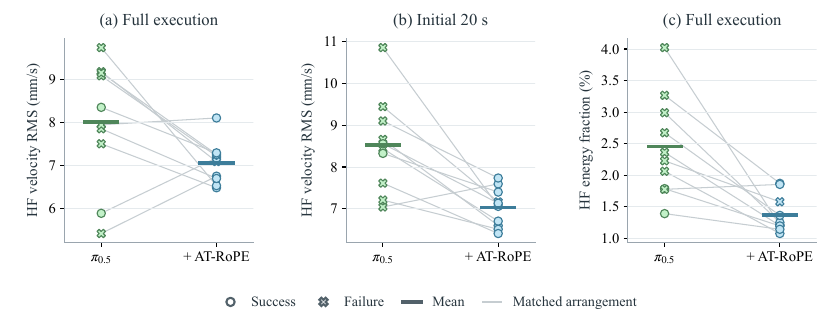}
    \caption{\textbf{Paired real-world motion comparisons.}
    Each line connects executions with matched initial arrangements; symbols indicate task success or failure, and horizontal bars denote group means.
    All panels use the $>2$-Hz band.
    The initial 20-s comparison retains a common duration while both methods have similar mean movement speeds (Table~\ref{tab:cylinder_motion}).}
    \label{fig:cylinder_motion}
\end{figure}

\noindent\textbf{Quantitative comparison.}
Table~\ref{tab:cylinder_motion} summarizes the measured trajectories, and Figure~\ref{fig:cylinder_motion} shows individual matched executions and their outcomes.

\begin{table}[!ht]
    \centering

    \caption{\textbf{Measured motion in matched cylinder-insertion executions.}
    All metrics are computed from measured end-effector motion.
    Mean $\pm$ sample standard deviation across executions.
    HF denotes frequencies above 2\,Hz.
    RMS and energy fraction describe absolute and relative velocity fluctuations, respectively; speed and path length provide movement context.}
    \label{tab:cylinder_motion}
    \small
    \setlength{\tabcolsep}{4pt}
    \begin{tabular*}{\linewidth}{@{\extracolsep{\fill}}cccc@{}}
        \toprule
        Window & Metric & $\pi_{0.5}$ & + AT-RoPE \\
        \midrule
        \multirow{4}{*}{Full execution} & HF velocity RMS (mm/s) & $8.01\pm1.44$ & $\mathbf{7.06\pm0.48}$ \\
        & HF energy fraction (\%) & $2.46\pm0.80$ & $\mathbf{1.37\pm0.29}$ \\
        & Mean speed (mm/s) & $36.11\pm11.06$ & $42.16\pm4.60$ \\
        & Path length (m) & $2.46\pm0.68$ & $2.08\pm0.17$ \\
        \midrule
        \multirow{4}{*}{Initial 20\,s} & HF velocity RMS (mm/s) & $8.52\pm1.13$ & $\mathbf{7.03\pm0.46}$ \\
        & HF energy fraction (\%) & $1.69\pm0.44$ & $\mathbf{1.21\pm0.20}$ \\
        & Mean speed (mm/s) & $50.27\pm6.32$ & $49.05\pm3.72$ \\
        & Path length (m) & $1.005\pm0.126$ & $0.981\pm0.074$ \\
        \bottomrule
    \end{tabular*}
\end{table}

\paragraph{Quantitative execution advantages.}
Table~\ref{tab:cylinder_motion} and Figure~\ref{fig:cylinder_motion} show that AT-RoPE reduces high-frequency velocity fluctuations during real-world cylinder insertion.
Over full executions, mean HF RMS decreases from 8.01 to 7.06\,mm/s (11.9\%), and the HF energy fraction decreases from 2.46\% to 1.37\% (44.0\%), even as mean movement speed increases from 36.11 to 42.16\,mm/s.
In the initial 20\,s, HF RMS decreases from 8.52 to 7.03\,mm/s (17.5\%), while mean speeds differ by only 2.4\% and path lengths remain similar (1.005 versus 0.981\,m).
This equal-duration comparison shows lower high-frequency fluctuations at comparable movement levels.
AT-RoPE also has smaller standard deviations for both HF metrics in both windows, indicating more consistent motion quality across initial arrangements.
The paired comparisons in Figure~\ref{fig:cylinder_motion} make the within-arrangement changes visible alongside success and failure outcomes.
Together, these results support smoother and more consistent real-world execution in this precision-sensitive task.

\subsection{Key-Stage Behavior and Failure Reduction}
\label{app:cylinder_behavior}

\begin{figure}[!ht]
    \centering

    {\small\textbf{(a) Grasp-to-insertion transition}\par}
    \includegraphics[width=\linewidth]{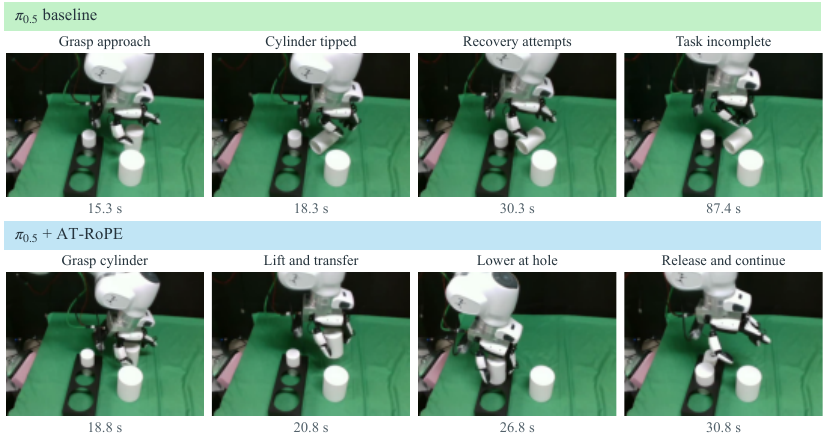}
    \par\smallskip
    {\small\textbf{(b) Successful final-cylinder placement}\par}
    \includegraphics[width=\linewidth]{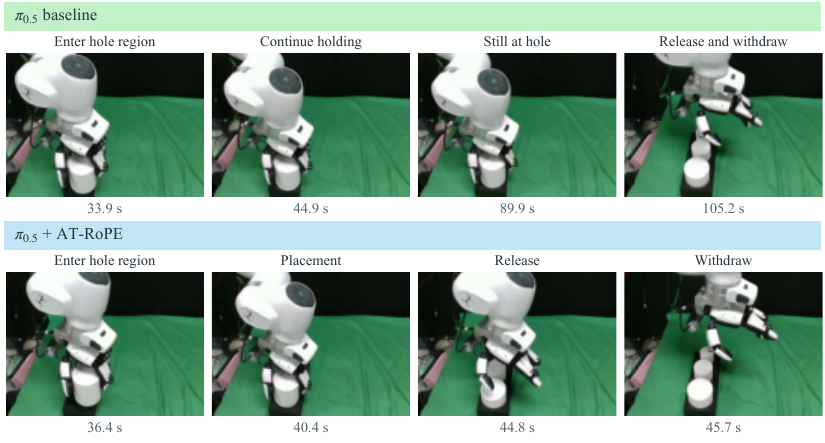}
    \caption{\textbf{Matched real-world execution behavior.}
    (a) The baseline tips the medium cylinder and fails to recover; AT-RoPE completes transfer, insertion, and release.
    (b) Both methods succeed, but AT-RoPE reaches release and withdrawal sooner in this example.
    Rows compare selected stages with a fixed spatial crop; timestamps give elapsed time after the first command.}
    \label{fig:cylinder_behavior}
\end{figure}

Matched cylinder executions link these trajectory measurements to task outcomes.
Success increases from 20\% to 90\%, while the proportion of executions with tipping followed by incomplete recovery or insertion decreases from 70\% to 10\%.
The tipping category includes reorientation without subsequent task completion; the remaining baseline failure involves incomplete final placement.
Figure~\ref{fig:cylinder_behavior} connects these outcomes to observable transitions, consistent with ordered action transport's purpose of coordinating successive candidate actions.

\end{document}